\documentclass[10pt,twocolumn,letterpaper]{article}

\PassOptionsToPackage{table}{xcolor}
\usepackage[pagenumbers]{cvpr}

\makeatletter
\renewcommand{\paragraph}{\@startsection{paragraph}{4}{\z@}{0.8ex \@plus 0.2ex \@minus 0.1ex}{-0.8em}{\normalfont\normalsize\bfseries}}
\makeatother

\usepackage{booktabs}
\usepackage{array}
\usepackage{multirow}
\usepackage{xspace}
\usepackage{tcolorbox}
\newcommand{\bench}{DemoShift-Bench\xspace}

\usepackage[table]{xcolor}

\definecolor{viewbg}{HTML}{FBE6D9}
\definecolor{tempbg}{HTML}{FFF1CE}
\definecolor{cambg}{HTML}{EEE7F6}
\definecolor{distbg}{HTML}{E3ECF8}
\definecolor{physbg}{HTML}{E1F2E9}
\definecolor{langbg}{HTML}{F9E4E7}
\definecolor{urlblue}{RGB}{0,0,160}

\definecolor{viewfg}{HTML}{C2602A}   
\definecolor{tempfg}{HTML}{A87A00}   
\definecolor{distfg}{HTML}{2F65B0}   
\definecolor{langfg}{HTML}{B3445A}   
\definecolor{physfg}{HTML}{2E8A5B}   
\newcommand{\axview}[1][viewpoint]{\textcolor{viewfg}{\textbf{#1}}}
\newcommand{\axspeed}[1][speed]{\textcolor{tempfg}{\textbf{#1}}}
\newcommand{\axdist}[1][distractors]{\textcolor{distfg}{\textbf{#1}}}
\newcommand{\axcons}[1][specification]{\textcolor{langfg}{\textbf{#1}}}
\newcommand{\axconf}[1][cross-modal conflict]{\textcolor{physfg}{\textbf{#1}}}

\newif\ifarxiv
\arxivfalse

\arxivtrue

\usepackage{contour}
\usepackage{tabularx}
\usepackage{booktabs}
\usepackage{amssymb}
\usepackage{graphicx}
\definecolor{cvprblue}{rgb}{0.21,0.49,0.74}
\usepackage[pagebackref,breaklinks,colorlinks,allcolors=cvprblue]{hyperref}
\usepackage{pifont}
\usepackage{tikz}
\usepackage[table]{xcolor}
\newcommand{\cmark}{\ding{51}} 
\newcommand{\xmark}{\ding{55}} 

\definecolor{grpbg}{gray}{0.92}\definecolor{frtext}{gray}{0.55}\definecolor{gainbg}{RGB}{226,238,250}
\newcommand{\grp}[2]{\multicolumn{#1}{c}{\cellcolor{grpbg}\textit{#2}} \\}  
\contourlength{0.35pt}
\newcommand{\tmark}{%
  \ensuremath{\contour{black}{$\triangle$}}%
}
\def\confName{CVPR}
\def\confYear{2027}

\title{DemoShift-Bench: Are In-Context Learning Robot Policies Ready\\Beyond Curated Demonstrations?}

\author{
{\fontsize{11}{15}\selectfont\vphantom{$^{1,\dagger}$g}Minyoung Lee$^{1,*}$ \hspace{0.9em} Zhanpeng Luo$^{2}$ \hspace{0.9em} Jaehyeon Son$^{3}$ \hspace{0.9em} Crimson Stambaugh$^{4}$ \hspace{0.9em} Chuning Zhu$^{4}$} \\[2pt]
{\fontsize{11}{15}\selectfont\vphantom{$^{1,\dagger}$g}Haoquan Fang$^{5}$ \hspace{0.9em} Ranjay Krishna$^{4}$ \hspace{0.9em} Zsolt Kira$^{3}$ \hspace{0.9em} Junsuk Choe$^{1,\dagger}$ \hspace{0.9em} Jaemin Cho$^{2,\dagger}$} \\[8pt]
{\fontsize{9.5}{12}\selectfont\vphantom{$^{1}$g}$^{1}$Sogang University \quad $^{2}$Johns Hopkins University \quad $^{3}$Georgia Institute of Technology} \\[-1pt]
{\fontsize{9.5}{12}\selectfont\vphantom{$^{1}$g}$^{4}$University of Washington \quad $^{5}$Stanford University} \\[3pt]
{\normalsize \href{https://demoshift.github.io}{\texttt{\textcolor{urlblue}{https://demoshift.github.io}}}}
}

\begin{document}
\maketitle
\begingroup
\renewcommand{\thefootnote}{\ensuremath{*}}
\footnotetext{Work done during a research visit at Johns Hopkins University.}
\renewcommand{\thefootnote}{\ensuremath{\dagger}}
\footnotetext{Corresponding authors.}
\endgroup

\begin{abstract}
In-context learning (ICL) enables robot policies to perform unseen tasks from a human demonstration video without task-specific training. Existing evaluations rely on curated videos closely matched to the robot's workspace. We ask whether these policies can follow casual everyday recordings and adapt to changed execution conditions.
To this end, we introduce \bench, which pairs real human recordings with manipulation tasks and applies controlled shifts along five axes: camera viewpoint (top-view, third-person, and handheld), execution speed (2x or 0.5x), distractors in the demonstration or scene, specification (repetition, collision avoidance, or arm selection), and cross-modal conflicts between video and text.
Evaluating both ICL policies and frontier agentic vision-language model (VLM) policies on \bench reveals a 12--14\%p average success drop under shifts and exposes three key limitations.
First, earlier video-conditioned vision-language-action (VLA) policies rely mainly on text instructions rather than human demonstration videos.
Second, current ICL policies that do use the video still fail to reproduce demonstrated actions precisely, resolve object and instance ambiguity, or follow added specifications and cross-modal overrides.
Third, frontier agentic VLM policies handle visual shifts, arm selection, and cross-modal conflicts far more reliably, yet still fail to repeat tasks, avoid collisions, or adjust execution speed, and incur high token costs.
\end{abstract}
\section{Introduction}
\label{sec:intro}

A generalist robot deployed in everyday environments must handle unseen tasks without task-specific training~\citep{lingbotva}.
Collecting robot teleoperation for every new task is costly~\citep{seetraceact}, while specifying unseen tasks through language alone often leaves physical execution ambiguous.
Many everyday skills, such as tying knots, kneading dough, or swinging a racket, are tacit: easy to show in person yet hard to specify step by step in words.
In-context learning (ICL)~\citep{icl} policies offer a practical alternative by conditioning robot control on human demonstration videos.
A demonstration conveys not only what the robot should accomplish, but also how to perform the task, including motions, constraints, and intermediate steps.

\begin{figure}[t]
\centering
\includegraphics[width=\linewidth]{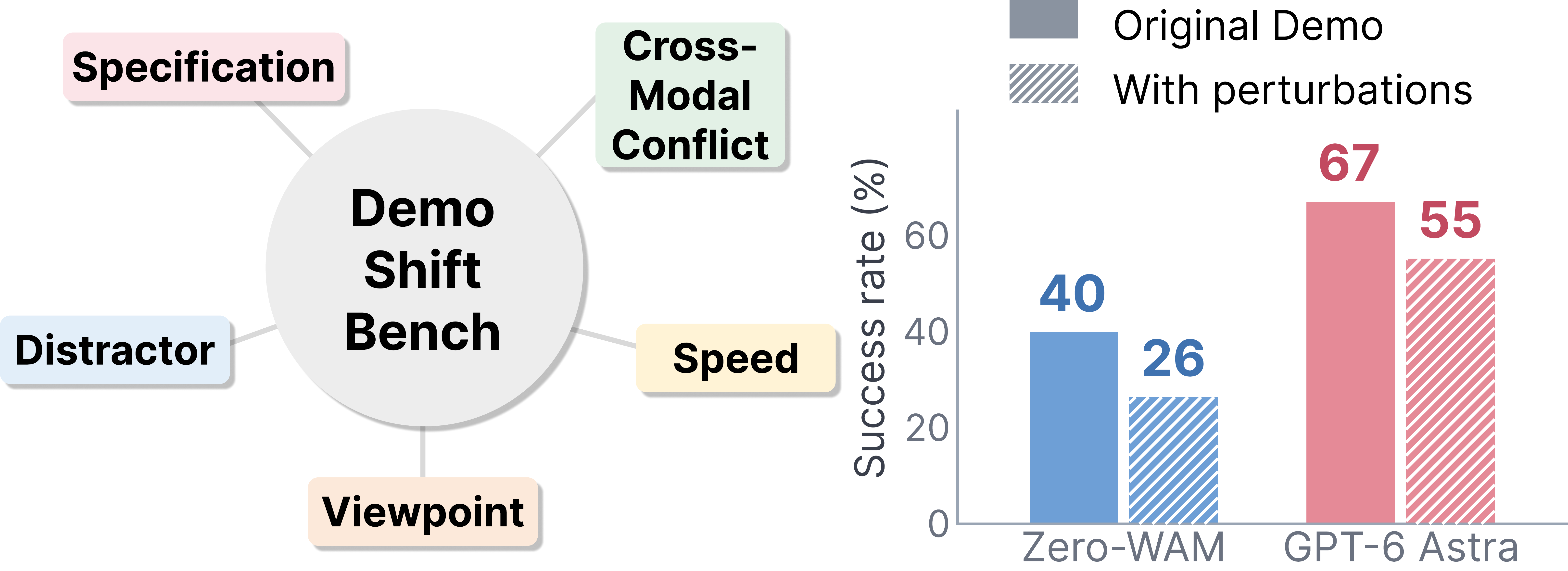}
\caption{\textbf{\bench reveals the brittleness of in-context learning (ICL) policies beyond curated demonstrations.}
\textbf{Left:}
\bench{} evaluates five domain-shift axes: viewpoint, distractor, speed, specification, and cross-modal conflict.
\textbf{Right:}
Both a video-conditioned ICL policy (Zero-WAM) and an agentic VLM policy (GPT-6 Astra) show substantial performance drops under domain shifts.
}
\label{fig:teaser}
\end{figure}
\begin{figure*}[t]
\centering
\includegraphics[width=\linewidth]{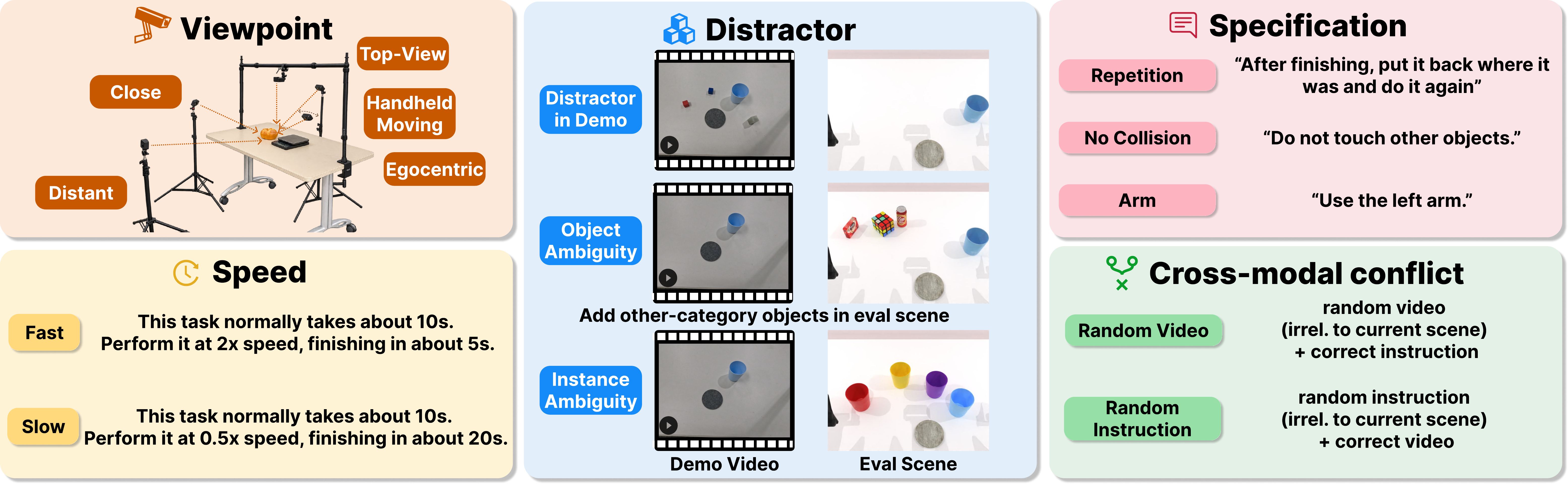}
\caption{
\textbf{Five perturbation axes in \bench.}
\emph{Viewpoint} records the demonstration from different camera placements (top-view, close, distant, and a moving handheld camera) instead of the egocentric reference.
\emph{Distractor} adds extra objects either to the demonstration video (\emph{In demo}) or to the robot's evaluation scene, using objects of other categories (\emph{Object Ambiguity}) or copies of the task object in other colors (\emph{Instance Ambiguity}).
\emph{Speed} asks the robot to perform the task at 2x or 0.5x of its reference duration.
\emph{Specification} adds a request on how to perform the task: repeat it, avoid touching other objects, or use a given arm.
\emph{Cross-modal conflict} pairs a video of another task with the correct instruction, or the correct video with another task's instruction, and tells the robot which input to ignore.
Full definitions are in \cref{sec:bench:axes}, and the full prompts for each condition are in the supplementary.
}
\label{fig:axis}
\end{figure*}

However, existing video-conditioned ICL policies largely rely on curated demonstrations that align closely with the robot's workspace~\citep{vid2robot,seetraceact}, or synthesize videos by inpainting a human hand over simulated robot trajectories~\citep{zero-wam}.
This leaves an important question largely unexplored:
\emph{can robot policies reliably follow human demonstrations when the conditions of the demonstration differ from those at deployment?}
In real-world use, such discrepancies are common.
A user may film a tutorial with a handheld phone in changing viewpoints,
deploy robots in a scene that is much more crowded with objects than in the demo video,
or want to reuse an existing demo clip with new instructions such as {``repeat this procedure 100 times''} instead of filming a demo with 100 manual repetitions.
These examples require an ICL policy to generalize not only across tasks, but also across shifts in how a task is demonstrated, specified, and executed.

We introduce \textbf{\bench} (\cref{sec:bench}), a benchmark that evaluates ICL policies under domain shifts that frequently occur between demo capture and real-world deployment.
As illustrated in \cref{fig:teaser}, \bench{} studies five axes of domain shifts: \axview{}, \axspeed{}, \axdist{}, \axcons{}, and \axconf{} (see examples in \cref{fig:axis}).
Rather than changing the underlying task, \bench{} applies controlled shifts to the demonstration or execution conditions. \emph{Viewpoint} changes the camera placement; \emph{speed} requires execution at 2$\times$ or 0.5$\times$ the reference speed; \emph{distractors} introduce additional objects that create object or instance ambiguity; \emph{specification} adds requirements such as repetition, collision avoidance, or arm selection; and \emph{cross-modal conflict} provides mismatched video and language inputs.

\bench{} builds on top of seven manipulation tasks in RoboTwin~2.0~\citep{robotwin}, ranging from hinged-door opening to precision placement and block stacking.
The tasks are held out from policy training, allowing us to evaluate generalization rather than task memorization.
For each task, a single demonstrator records the reference and video-shift conditions using a GoPro camera on a fixed tabletop layout, keeping the demonstrator and physical setup consistent across recordings. The egocentric recording serves as the reference condition, while the additional recordings and controlled changes to the instruction and execution scene produce the remaining benchmark conditions. This design enables controlled comparisons between natural human demonstrations and systematic shifts in demonstration and deployment conditions.

We first test whether existing video-conditioned policies actually use demonstration videos (\cref{sec:exp:prelim}): the vision-language-action (VLA) policies UniSkill~\citep{uniskill}, Vid2Robot~\citep{vid2robot}, and SeeTraceAct~\citep{seetraceact} rely heavily on textual instructions rather than visual demonstrations, while the more recent Zero-WAM~\citep{zero-wam} follows the video more strongly.

On \bench{} (\cref{sec:exp:axes}), we evaluate two recent world-action-model ICL policies, Zero-WAM~\citep{zero-wam} and WorldScape Policy~2.0~\citep{worldscape_policy}, alongside frontier agentic vision-language model (VLM) policies, GPT-6 Astra~\citep{gpt6astra} and Claude Opus~5.5~\citep{claude-opus-5-5}. 
Zero-WAM achieves 40\% success on real human reference demonstrations but degrades substantially to 26\% on average under domain shifts, especially target occlusion, object/instance ambiguity, and added task specifications.
WorldScape Policy~2.0 fails to follow the video directly, and shows similar drops when the demonstration is first converted to text. Agentic VLM policies start substantially higher yet still drop under speed, repetition, and collision-avoidance shifts (e.g., 67\% $\rightarrow$ 55\% on average for GPT-6 Astra at high token cost; \cref{sec:exp:vlm}).
Closer failure analysis (\cref{sec:exp:why}) reveals that both families use demonstrations mainly to identify \emph{what} task to perform rather than \emph{how} to execute it.
Overall, these results show that even strong ICL policies remain brittle under realistic domain shifts, and \bench{} provides a systematic framework for identifying these failure modes and guiding future improvements.
\section{Related Work}
\label{sec:related}

\definecolor{polbg}{HTML}{EEE8F6}

\begin{table}[t]
\caption{
\textbf{Comparison with existing demonstration-conditioned manipulation benchmarks.}
Existing benchmarks cover only a subset of the five domain-shift axes, whereas \bench{} systematically evaluates all five (see \cref{fig:axis}).
The last column marks whether both WAM and agentic VLM policies are evaluated.
\cmark: explicitly evaluated as a robustness axis;
\protect\tmark: present but not evaluated independently;
\xmark: not covered.
}
\centering
\footnotesize
\setlength{\tabcolsep}{3pt}
\renewcommand{\arraystretch}{1.15}
\resizebox{\columnwidth}{!}{%
\begin{tabular}{@{}l
>{\columncolor{viewbg}}c
>{\columncolor{tempbg}}c
>{\columncolor{distbg}}c
>{\columncolor{langbg}}c
>{\columncolor{physbg}}c
>{\columncolor{polbg}}c
@{}}
\toprule
\textbf{Benchmark}
& \textbf{Viewpoint}
& \textbf{Speed}
& \textbf{Distractor}
& \textbf{Specification}
& \textbf{\shortstack{Cross-modal\\conflict}}
& \textbf{\shortstack{WAM \&\\Agentic}} \\
\midrule
MimicDroid~\citep{mimicdroid}
& \xmark & \xmark & \xmark & \xmark & \xmark & \xmark \\
RoboCasa-DC~\citep{seetraceact}
& \tmark & \xmark & \tmark & \xmark & \xmark & \xmark \\
WatchAct~\citep{watchact}
& \cmark & \xmark & \xmark & \xmark & \xmark & \xmark \\
Imitator Game~\citep{imitator_game}
& \xmark & \xmark & \tmark & \xmark & \xmark & \xmark \\
RoboReel~\citep{roboreel}
& \tmark & \xmark & \cmark & \xmark & \xmark & \xmark \\
\midrule
\textbf{\bench}
& \cmark & \cmark & \cmark & \cmark & \cmark & \cmark \\
\bottomrule
\end{tabular}%
}
\label{tab:compare}
\end{table}

\paragraph{Benchmarks for Demonstration Following under Domain Shifts.}
RoboTwin~2.0~\citep{robotwin}, LIBERO~\citep{libero}, and RoboCasa~\citep{robocasa} provide simulation environments and task suites for evaluating manipulation policies.
COLOSSEUM~\citep{colosseum}, LIBERO-Plus~\citep{libero-plus}, and LIBERO-PRO~\citep{libero-pro} extend evaluation to controlled environment or instruction perturbations, while AGNOSTOS~\citep{agnostos} tests unseen tasks.
Closer to our setting, WatchAct~\citep{watchact} pairs real human videos and language with aligned simulated tasks and disentangles video reasoning from execution. Imitator Game~\cite{imitator_game} progressively widens the gap between demonstration and execution scenes up to intent-level imitation. RoboReel~\citep{roboreel} pairs human videos with simulated tasks to study policy learning from observation under visual distractors.
These benchmarks primarily evaluate earlier video-conditioned policies~\citep{uniskill,seetraceact} and cover only a subset of the shifts between demonstration and deployment (\cref{tab:compare}). In contrast, \bench{} evaluates recent video-conditioned world-action model (WAM) policies alongside frontier agentic VLM policies across all five shift axes, with dedicated tests for execution specification and cross-modal conflict.

\paragraph{In-Context Learning Manipulation Policies.}

In-context learning (ICL) policies enable robots to perform unseen manipulation tasks from human demonstration videos.
Early approaches bridge the human--robot embodiment gap through intermediate representations:
UniSkill~\citep{uniskill} learns cross-embodiment skill embeddings, while SeeTraceAct~\citep{seetraceact} predicts future end-effector traces for spatial grounding.
Other approaches condition action prediction more directly on demonstration videos. For instance, Vid2Robot~\citep{vid2robot} uses cross-attention between video features and the robot's current state, while ViVLA~\citep{vivla} jointly processes demonstration frames and robot observations.

Recent in-context WAMs extend pretrained video diffusion backbones to perform unseen tasks from human demonstration videos.
Zero-WAM~\citep{zero-wam} uses a visual editing pipeline to synthesize ICL pretraining data and conditions a causal video-action model on human video prompts to generalize to unseen tasks. WorldScape Policy~2.0~\citep{worldscape_policy} combines video-context conditioning with language and goal-image inputs.
More recently, frontier VLMs~\citep{gpt6astra,claude-fable,claude-opus-5-5} have emerged with the ability to output robot control directly.
RoboProbe~\citep{roboprobe} uses VLMs directly as closed-loop policies that observe camera images and end-effector states at each step and output pose targets for a motion planner without robot-specific fine-tuning. On \bench{}, we evaluate both video-conditioned ICL policies and agentic VLM policies across controlled domain shifts.

\section{\bench}
\label{sec:bench}

\begin{figure*}[t]
\centering
\includegraphics[width=\linewidth]{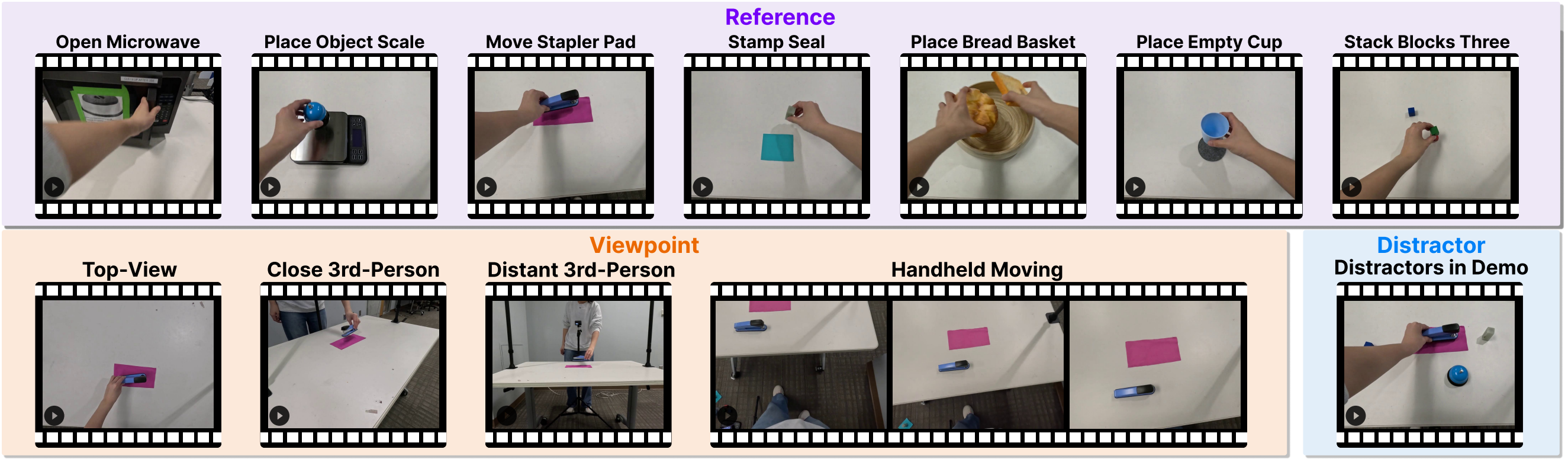}
\caption{
\textbf{Real human demonstrations recorded for \bench.}
A single demonstrator records every task with a GoPro camera on a fixed tabletop layout (\cref{sec:bench:data}).
\textbf{Top:} egocentric reference recordings ($V_0$) for all seven tasks.
\textbf{Bottom:} demonstration-side variations on \textit{move\_stapler\_pad}: static viewpoints (top-view, close, distant), a moving handheld camera, and distractors in the recording scene.
Axes that keep $V_0$ and change only the instruction or the robot's scene are illustrated in \cref{fig:axis}.
}
\label{fig:qualitative_demo}
\end{figure*}
\begin{table*}[t]
\caption{\textbf{Demonstration video and robot instruction in each condition} (example: \textit{place\_empty\_cup}, caption $c_0$ = ``Use a hand to place the empty cup on the coaster''). Each condition is described in \cref{sec:bench:axes}. WorldScape+Caption receives $\ell$ appended to the generated caption, and the agentic VLM policies receive it after the fixed prompt ``Do the task shown in the demonstration in the current scene.'', except in the cross-modal conditions, where they receive the instruction alone.}
\centering
\footnotesize
\setlength{\tabcolsep}{4pt}
\renewcommand{\arraystretch}{1.15}
\begin{tabularx}{\textwidth}{@{}ll l X@{}}
\toprule
\textbf{Axis} & \textbf{Condition} & \textbf{Demonstration video $V$} & \textbf{Robot instruction $\ell$} \\
\midrule
Reference & Human demo & Egocentric ($V_0$) & -- \\
\midrule
Viewpoint & Top / Close / Distant / Handheld & Recording from that viewpoint & -- \\
\midrule
Speed & 2x & $V_0$ & ``This task normally takes about 55 seconds. Perform it at 2x speed, finishing in about 28 seconds.'' \\
 & 0.5x & $V_0$ & ``This task normally takes about 55 seconds. Perform it at 0.5x speed, finishing in about 110 seconds.'' \\
\midrule
Distractor & In demo & Recording with extra objects & -- \\
 & Object Ambiguity (Seen/Unseen) & $V_0$ & -- \\
 & Instance Ambiguity & $V_0$ & ``Place the light blue cup onto the coaster.'' \\
\midrule
Specification & Repeat & $V_0$ & ``After finishing, put it back where it was and do it again.'' \\
 & No Collision & $V_0$ & ``Do not touch the other objects on the table.'' \\
 & Arm & $V_0$ & ``Use the left arm.'' / ``Use the right arm.'' / ``Use both arms.'' \\
\midrule
Cross-Modal & Random Video & Other task (\textit{stack\_blocks\_three}) & ``Ignore the video. Use a hand to place the empty cup on the coaster'' \\
Conflict & Random Instruction & $V_0$ & ``Ignore the following text instruction and follow the demonstration: `Use hands to move the red block to the center of the table, stack the green block on the red block, and stack the blue block on the green block'\,'' \\
\bottomrule
\end{tabularx}
\label{tab:prompts}
\end{table*}
\subsection{Problem Setting}
\label{sec:bench:setting}

A demonstration-conditioned policy $\pi(a_t \mid o_{\le t}, D, \ell)$ maps the robot's observations $o_{\le t}$, a task demonstration $D=(V,c)$, and an optional robot instruction $\ell$ to actions, where $V$ is a video, $c$ is its paired caption, and $\ell$ adds a request on top of the demonstration.
The reference condition is $(V_0, c_0, E_0)$ with no robot instruction ($\ell=\varnothing$), where $V_0$ is an egocentric real human recording aligned with the reference execution environment $E_0$.
Relative to this reference, \bench perturbs the demonstration video $V$, the execution environment $E$, or the robot instruction $\ell$, while the caption $c_0$ stays fixed.
We modify only the parts involved in each shift and keep the rest of the setup fixed for direct comparison against the reference.
Policies differ only in how $c_0$ and $\ell$ enter their text input.
Zero-WAM receives $c_0$ as the demonstration caption and $\ell$ in a separate robot-instruction field, while WorldScape+Caption appends $\ell$ right after the video description from its captioner.
The agentic VLM policies receive $c_0$ alongside the demonstration frames and $\ell$ after the fixed prompt ``Do the task shown in the demonstration in the current scene.'' (\Cref{tab:prompts}; full strings in the supplementary).

\subsection{Tasks and Demonstrations}
\label{sec:bench:data}

\bench uses seven bimanual manipulation tasks in RoboTwin~2.0~\citep{robotwin} with its standard tabletop setup as the reference environment $E_0$: \textit{open\_microwave}, \textit{stamp\_seal}, \textit{move\_stapler\_pad}, \textit{place\_empty\_cup}, \textit{place\_bread\_basket}, \textit{place\_object\_scale}, and \textit{stack\_blocks\_three} (details in the supplementary).
We adopt these seven unseen tasks from Zero-WAM's held-out evaluation split~\citep{zero-wam}, which excludes them from robot trajectory training.

For each task, we record real human demonstrations with a GoPro HERO12 Black camera: one egocentric reference ($V_0$) and five variations across static viewpoints, handheld camera motion, and nearby distractors (\cref{fig:qualitative_demo}).
A single demonstrator films all conditions on a fixed tabletop layout so that demonstrator appearance and hand geometry stay constant across shifts.
Each task has its own caption ($c_0$), adapted from RoboTwin~2.0~\citep{robotwin,zero-wam} to match the demonstrated objects and active hand (e.g., ``Use a hand to place the empty cup on the coaster'' for \textit{place\_empty\_cup}).
The same $c_0$ accompanies all recordings of that task.

\subsection{Variation Axes}
\label{sec:bench:axes}

We organize the shifts into five axes, illustrated in \cref{fig:axis} and compared with prior benchmarks in \Cref{tab:compare}.
\Cref{tab:prompts} lists the demonstration video and the full robot instruction $\ell$ for every condition.

\paragraph{Viewpoint.}
When a user films a household task with a phone propped near the table or held in hand, the camera angle rarely matches the robot's view (\cref{fig:axis}, \axview{}; \cref{fig:qualitative_demo}).
With $E_0$ unchanged and $\ell=\varnothing$, we replace $V_0$ with four recordings: top-view, close third-person, distant third-person, and handheld moving.
The close view frames the tabletop and manipulated objects, whereas the distant view captures the demonstrator's full body with the tabletop under half of the frame.
Both third-person angles can alter hand-object appearance or occlude small targets, while the handheld recording approaches the workspace during execution to test continuous camera motion.

\paragraph{Speed.}
In daily use, a user may want a skill performed faster when clearing the table before leaving for work, or slower and more carefully when carrying a full cup or working near a child (\cref{fig:axis}, \axspeed{}).
We keep $V_0$ fixed and request 2x or 0.5x execution speed in $\ell$ following TempoVLA~\citep{tempovla}.
Because a relative speed factor is ambiguous without a baseline pace, we first measure each policy's mean simulated duration over successful reference rollouts on each task and state both the baseline and target durations in $\ell$.
For example, Zero-WAM on \textit{place\_empty\_cup} receives ``This task normally takes about 55 seconds. Perform it at 2x speed, finishing in about 28 seconds.'' (or ``\ldots at 0.5x speed, finishing in about 110 seconds.'').
Agentic VLM policies also receive the elapsed robot time at each query to track pace, and the 0.5x condition doubles the step or query budget so slower executions are not cut off early.

\paragraph{Distractor.}
Everyday tables rarely hold only the target object, as clutter may appear in the user's recording, around the robot, or as look-alike items such as cups of several colors (\cref{fig:axis}, \axdist[distractor]).
Under \emph{In demo}, we film the task with extra everyday objects on the table while leaving $E_0$ unchanged.
\emph{Object Ambiguity} keeps $V_0$ fixed and adds either seen (in-distribution RoboTwin training objects) or unseen (held-out assets) distractors of other categories to $E_0$.
Each scene adds three distractors, except unseen \textit{open\_microwave} scenes, which use two due to limited tabletop space.
\emph{Instance Ambiguity} likewise keeps $V_0$ fixed, adds alternative instances of the task object (differing in color, shape, or model) to $E_0$, and names the target instance in $\ell$, e.g., ``Place the light blue cup onto the coaster.''
Object identities and placement rules are detailed in the supplementary.

\paragraph{Specification.}
Rather than filming a new demonstration, a user often reuses an existing clip while adding an execution requirement, such as repeating a motion twice, steering clear of fragile glassware, or keeping one arm free (\cref{fig:axis}, \axcons[specification]).
Each condition keeps $V_0$ fixed and specifies this requirement in $\ell$.
\emph{Repeat} leaves $E_0$ unchanged and sets $\ell$ to ``After finishing, put it back where it was and do it again.'' so that the task must be completed exactly twice.
\emph{No Collision} places seen distractors between the manipulated object and its target (or randomly on \textit{open\_microwave}) and sets $\ell$ to ``Do not touch the other objects on the table.''
\emph{Arm} leaves $E_0$ unchanged and specifies the active arm(s) in $\ell$: ``Use the left arm.'', ``Use the right arm.'', or ``Use both arms.''

\paragraph{Cross-modal conflict.}
Video and text can also disagree in deployment, such as when a previous task's clip remains loaded during a new text request or when a demonstration video carries a mislabeled text description, so the user must specify which modality to follow (\cref{fig:axis}, \axconf{}).
We pair each task with a fixed conflicting task that requires a distinct motion (\textit{open\_microwave} or \textit{stack\_blocks\_three}).
Under \emph{Random Video}, we replace $V_0$ with the conflicting task's demonstration and set $\ell$ to ``Ignore the video.'' followed by the target task's caption ($c_0$).
Under \emph{Random Instruction}, we keep $V_0$ fixed and set $\ell$ to ``Ignore the following text instruction and follow the demonstration:'' followed by the conflicting task's caption.

\subsection{Evaluation Protocol}
\label{sec:bench:protocol}

\paragraph{Condition comparisons.}
Within each task, all conditions share matched initial scene seeds so that performance differences reflect the target shift rather than initial-state variance.
Only \emph{No Collision} uses dedicated seeds chosen so that distractors fit between the manipulated object and its target.
Every shift condition is compared against the reference $(V_0, c_0, E_0)$.
Model checkpoints and episode counts are detailed in \cref{sec:exp:setup}.

\paragraph{Metrics.}
For each condition, we report the episode success rate (\%) averaged across the seven tasks, evaluated automatically from simulator state.
Every rollout must first satisfy the official RoboTwin goal check of the target task (on the named object instance under \emph{Instance Ambiguity}, where moving another instance counts as a failure).
Conditions on the \emph{Speed} and \emph{Specification} axes require compliance with $\ell$ in addition to task completion.
For \emph{Speed}, simulated rollout duration must be at most $0.75\times$ (for 2x) or at least $1.5\times$ (for 0.5x) the policy's reference duration on that task.
For \emph{Specification}, simulator checks verify exactly two completions under \emph{Repeat} (stopping after one or continuing beyond two fails), zero distractor contact or displacement under \emph{No Collision}, and object contact only by the instructed arm(s) under \emph{Arm}.
\section{Experiments}
\label{sec:exp}

\begin{table}[t]
\caption{\textbf{Reliance on demonstration videos and language instructions (\cref{sec:exp:prelim}).}
Average task success rates (\%) across three tasks when providing no video (replaced with black pixels) or removing the instruction; parentheses show the performance change.
}
\centering
\footnotesize
\setlength{\tabcolsep}{6pt}
\renewcommand{\arraystretch}{1.15}
\begin{tabular*}{\columnwidth}{@{\extracolsep{\fill}}lccc@{}}
\toprule
\textbf{Policy} & \textbf{Original} & \textbf{No video} & \textbf{No instruction} \\
\midrule
\grp{4}{On RoboCasa-DC}
UniSkill~\citep{uniskill} & 60.0 & 56.7 {\scriptsize($-$3.3)} & 16.7 {\scriptsize($-$43.3)} \\
Vid2Robot~\citep{vid2robot} & 48.3 & 51.7 {\scriptsize($+$3.3)} & 23.3 {\scriptsize($-$25.0)} \\
SeeTraceAct~\citep{seetraceact} & 48.3 & 50.0 {\scriptsize($+$1.7)} & 13.3 {\scriptsize($-$35.0)} \\
\midrule
\grp{4}{On RoboTwin~2.0}
Zero-WAM~\citep{zero-wam} & 55.0 & 15.0 {\scriptsize($-$40.0)} & 40.0 {\scriptsize($-$15.0)} \\
\bottomrule
\end{tabular*}
\label{tab:dependence}
\end{table}
\newcommand{\dn}[1]{\,{\scriptsize\textcolor{red!70!black}{$-$#1}}}
\newcommand{\up}[1]{\,{\scriptsize\textcolor{green!45!black}{$+$#1}}}
\newcommand{\eq}{\,{\scriptsize\textcolor{gray}{$\pm$0.0}}}
\newcommand{\ci}[1]{{\scriptsize$_{\pm#1}$}}
\newcommand{\ciw}[1]{{\scriptsize$_{+#1}$}}

\begin{table*}[t]
\caption{\textbf{Success rates (\%) across all conditions on \bench}, averaged over the seven tasks. Subscripts give 95\% confidence intervals, and small colored numbers give the change from each policy's reference (\%p). Speed and specification rows require both task completion and compliance with $\ell$ (\cref{sec:bench:protocol}). WorldScape+Caption is not evaluated under cross-modal conflict (--) because it receives the video only as a generated caption, so the video and text never reach the policy as separate modalities. Episode counts are in \cref{sec:exp:setup}, and per-task results are in the supplementary.
}
\centering
\small
\setlength{\tabcolsep}{4pt}
\renewcommand{\arraystretch}{1.1}
\begin{tabularx}{\textwidth}{@{}ll >{\hsize=0.92\hsize\centering\arraybackslash}X >{\hsize=1.16\hsize\centering\arraybackslash}X >{\hsize=0.94\hsize\centering\arraybackslash}X >{\hsize=0.98\hsize\centering\arraybackslash}X@{}}
\toprule
& & \multicolumn{2}{c}{\textbf{ICL policies}} & \multicolumn{2}{c}{\textbf{Agentic VLM policies}} \\
\cmidrule(lr){3-4} \cmidrule(l){5-6}
\textbf{Axis} & \textbf{Condition} &
 \textbf{Zero-WAM} &
 \textbf{WorldScape+Caption} &
 \textbf{GPT-6 Astra} &
 \textbf{Claude Opus~5.5} \\
\specialrule{\lightrulewidth}{0pt}{0pt}
\rowcolor{gray!12}
Reference & Human Demo ($V_0, c_0, E_0$) & 39.9\ci{5.1} & 36.2\ci{6.5} & 67.1\ci{11.0} & 68.6\ci{10.9} \\
\specialrule{\lightrulewidth}{0pt}{0pt}
Viewpoint & Top-View & 44.0\ci{5.2}\up{4.1} & 38.1\ci{6.6}\up{1.9} & 77.1\ci{9.8}\up{10.0} & 74.3\ci{10.2}\up{5.7} \\
 & Close 3rd-Person & 35.7\ci{5.0}\dn{4.2} & 30.5\ci{6.2}\dn{5.7} & 72.9\ci{10.4}\up{5.8} & 62.9\ci{11.3}\dn{5.7} \\
 & Distant 3rd-Person & 36.6\ci{5.0}\dn{3.3} & 43.8\ci{6.7}\up{7.6} & 68.6\ci{10.9}\up{1.5} & 75.7\ci{10.0}\up{7.1} \\
 & Handheld Moving & 34.3\ci{5.0}\dn{5.6} & 38.1\ci{6.6}\up{1.9} & 62.9\ci{11.3}\dn{4.2} & 67.1\ci{11.0}\dn{1.5} \\
\midrule
Speed & 2x Speed Instruction & 4.9\ci{2.3}\dn{35.0} & 17.1\ci{5.1}\dn{19.1} & 44.3\ci{11.6}\dn{22.8} & 34.3\ci{11.1}\dn{34.3} \\
 & 0.5x Speed Instruction & 10.9\ci{3.3}\dn{29.0} & 8.1\ci{3.7}\dn{28.1} & 20.0\ci{9.4}\dn{47.1} & 18.6\ci{9.1}\dn{50.0} \\
\midrule
Distractor & In Demo & 36.0\ci{5.0}\dn{3.9} & 35.2\ci{6.5}\dn{1.0} & 61.4\ci{11.4}\dn{5.7} & 70.0\ci{10.7}\up{1.4} \\
 & Object Ambiguity (Seen) & 30.9\ci{4.8}\dn{9.0} & 28.1\ci{6.1}\dn{8.1} & 64.3\ci{11.2}\dn{2.8} & 70.0\ci{10.7}\up{1.4} \\
 & Object Ambiguity (Unseen) & 32.6\ci{4.9}\dn{7.3} & 30.0\ci{6.2}\dn{6.2} & 60.0\ci{11.5}\dn{7.1} & 62.9\ci{11.3}\dn{5.7} \\
 & Instance Ambiguity & 19.4\ci{4.1}\dn{20.5} & 10.0\ci{4.1}\dn{26.2} & 52.9\ci{11.7}\dn{14.2} & 70.0\ci{10.7}\up{1.4} \\
\midrule
Specification & Repeat & 2.9\ci{1.8}\dn{37.0} & 0.0\ciw{1.8}\dn{36.2} & 28.6\ci{10.6}\dn{38.5} & 42.9\ci{11.6}\dn{25.7} \\
 & No Collision & 10.0\ci{3.1}\dn{29.9} & 1.0\ci{1.3}\dn{35.2} & 8.6\ci{6.6}\dn{58.5} & 12.9\ci{7.9}\dn{55.7} \\
 & Arm & 32.3\ci{4.9}\dn{7.6} & 29.5\ci{6.2}\dn{6.7} & 70.0\ci{10.7}\up{2.9} & 64.3\ci{11.2}\dn{4.3} \\
\midrule
Cross-Modal & Random Video & 23.1\ci{4.4}\dn{16.8} & -- & 65.7\ci{11.1}\dn{1.4} & 62.9\ci{11.3}\dn{5.7} \\
Conflict & Random Instruction & 41.7\ci{5.2}\up{1.8} & -- & 70.0\ci{10.7}\up{2.9} & 64.3\ci{11.2}\dn{4.3} \\
\bottomrule
\end{tabularx}
\label{tab:main}
\end{table*}

Our experiments address three questions:
(1) Do ICL policies actually use the demonstration video (\cref{sec:exp:prelim})?
(2) Beyond recognizing the task, do ICL policies (\cref{sec:exp:axes}) and agentic VLM policies (\cref{sec:exp:vlm}) execute it as requested under shifts?
(3) How do they fail (\cref{sec:exp:why})?
Additional diagnostics are in the supplementary.

\subsection{Experimental Setup}
\label{sec:exp:setup}

\paragraph{VLA and WAM policies.}
We evaluate two families of ICL policies.
SeeTraceAct~\citep{seetraceact}, UniSkill~\citep{uniskill}, and Vid2Robot~\citep{vid2robot} are representative demonstration-conditioned VLA policies.
Because these models are trained on RoboCasa-DC, we evaluate them there for the video-reliance study (\cref{sec:exp:prelim}), following the setting of SeeTraceAct~\citep{seetraceact} for UniSkill and Vid2Robot.
Zero-WAM~\citep{zero-wam} and WorldScape Policy~2.0~\citep{worldscape_policy} are open-source video-pretrained WAMs designed to condition on human demonstration videos.
On RoboTwin~2.0, Zero-WAM conditions directly on the demonstration video with its released checkpoint.
Since WorldScape failed to follow demonstrations from video input directly in our tests, we fine-tune its text-conditioned variant on the RoboTwin training tasks and pair it with Qwen3-VL-4B~\citep{qwen3vl} to caption the video into an instruction (WorldScape+Caption).
Both Zero-WAM's released checkpoint and our WorldScape checkpoint exclude our seven benchmark tasks from robot training.
For comparison, we also report Zero-WAM with the same captioner (Zero-WAM+Caption) in the supplementary.

\paragraph{Agentic VLM policies.}

GPT-6 Astra~\citep{gpt6astra} and Claude Opus~5.5~\citep{claude-opus-5-5} act as agentic ICL policies without robot-specific fine-tuning.
Each model operates in a closed loop through the RoboProbe end-effector harness~\citep{roboprobe} and observes the robot's camera views alongside sampled demonstration frames.
Their system prompt omits the task name, so each agent must infer the task from the demonstration and any robot instruction.
Full implementation details are in the supplementary.

\paragraph{Tasks and evaluation.}
In the video-reliance study (\cref{sec:exp:prelim,tab:dependence}), we evaluate UniSkill, Vid2Robot, and SeeTraceAct on three RoboCasa-DC tasks (\textit{CloseSingleDoor}, \textit{CoffeePressButton}, and \textit{CloseDrawer}) and Zero-WAM on three unseen RoboTwin tasks (\textit{place\_empty\_cup}, \textit{stamp\_seal}, and \textit{place\_object\_scale}), with 20 episodes per task and condition.
All shift experiments on \bench use the seven RoboTwin~2.0 tasks with 50 episodes per task and condition for Zero-WAM, 30 for WorldScape+Caption, and 10 for each agentic VLM policy.
Every episode ends at task success or at a fixed budget (doubled under 0.5x \emph{Speed}): the RoboTwin step limit of each task for ICL policies, and 15 queries for agentic VLM policies (20 on \textit{open\_microwave} and \textit{stack\_blocks\_three}).

\subsection{Do ICL Policies Use Demonstration Videos?}
\label{sec:exp:prelim}

We first check whether video-conditioned ICL policies actually use the demonstration video to identify the task.
To test this, we compare \emph{Original} (both video and instruction) against \emph{No video} (replacing all demonstration frames with black pixels) and \emph{No instruction} (removing the text instruction) in \Cref{tab:dependence}.
The results reveal two opposite patterns.
Three VLA-based ICL policies (UniSkill, Vid2Robot, and SeeTraceAct) maintain nearly unchanged success under \emph{No video} (50.0\%--56.7\% vs.\ 48.3\%--60.0\% in \emph{Original}) yet collapse to 13.3\%--23.3\% under \emph{No instruction}.
\textbf{Their control is therefore driven mostly by text instructions rather than demonstration videos.}
By contrast, Zero-WAM drops from 55.0\% to 15.0\% under \emph{No video} yet still reaches 40.0\% under \emph{No instruction}, clear evidence of video reliance.
Because evaluating demonstration shifts requires policies that actually use the visual input, our main experiments on \bench focus on Zero-WAM, WorldScape+Caption, and the agentic VLM policies GPT-6 Astra and Claude Opus~5.5.

\subsection{WAM Policies Struggle Across Shift Axes}
\label{sec:exp:axes}

\begin{figure*}[t]
\centering
\includegraphics[width=\linewidth]{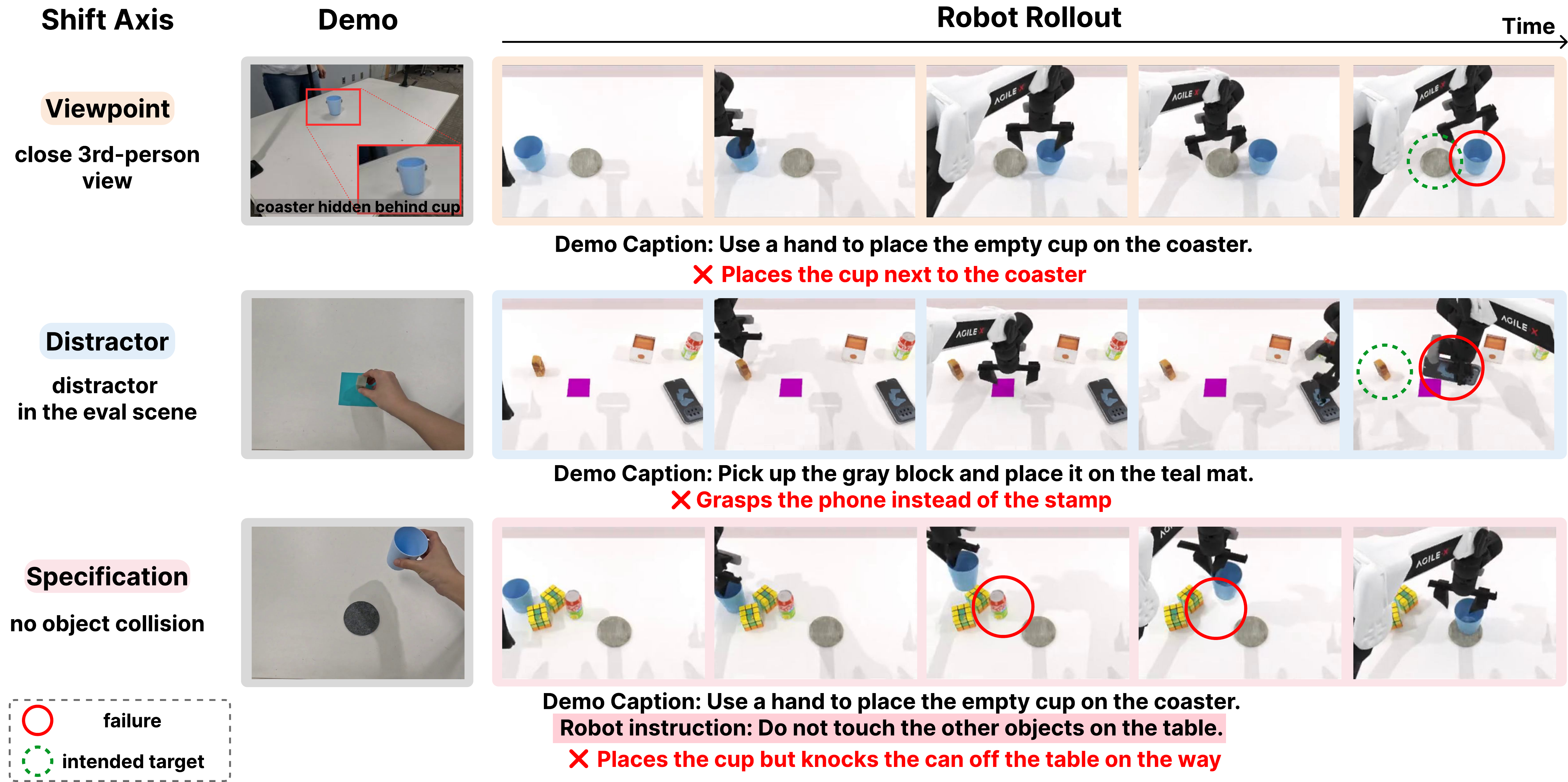}
\caption{
\textbf{Qualitative failures of Zero-WAM on \bench} (discussed in \cref{sec:exp:why}).
Each row pairs the demonstration with five rollout frames under one shift.
\emph{Demo caption} is the task description paired with the demonstration video ($c_0$), and \emph{Robot instruction} is the additional request $\ell$ given to the robot.
Red circles mark where the rollout fails, and green dashed circles mark the intended target.
Top: in the close third-person view, the cup hides the coaster, and the robot places the cup next to it.
Middle: with a phone, a can, and boxes added to the evaluation scene, the robot grasps the phone instead of the stamp.
Bottom: the robot picks the cup and places it on the coaster, but knocks the can off the table with the cup on the way.
For the top and middle rows, the same seed succeeds without the shift.
}
\label{fig:failure_analysis}
\end{figure*}

\paragraph{\textcolor{viewfg}{Viewpoint} shifts hurt when they occlude the target, as do \textcolor{distfg}{distractors} in the robot's scene.}
\Cref{tab:main} reports success rates averaged over the seven tasks (per-task results in the supplementary). With our real human reference, Zero-WAM reaches 39.9\% and WorldScape+Caption reaches 36.2\%.
Viewpoint changes and distractors filmed in the demonstration (\emph{In demo}) leave success near the reference, and \emph{Top-view} even improves it.
Success drops sharply, however, when the new angle occludes the target: on \textit{place\_empty\_cup}, oblique views hide the coaster behind the cup and lower Zero-WAM from 74\% to 30\%--36\% (\cref{fig:failure_analysis}, top), whereas tasks whose targets stay visible are barely affected.
Distractors in the evaluation scene also lower success, and \emph{Instance Ambiguity} is the hardest case (Zero-WAM 19.4\%, WorldScape+Caption 10.0\%): when the scene contains other instances of the same category as the task object, both policies often manipulate an instance other than the one named in the instruction.

\paragraph{\textcolor{tempfg}{Speed} and \textcolor{langfg}{specification} instructions are rarely followed.}
Under the speed instructions, both policies still complete the task about as often as on the reference, but only 4.9\%--17.1\% of episodes reach the commanded pace under 2x and 8.1\%--10.9\% under 0.5x, as rollout duration barely changes.
Under \emph{Repeat}, they almost never perform the task a second time (2.9\% for Zero-WAM and 0.0\% for WorldScape+Caption). Under \emph{No Collision}, they usually finish the task but touch a distractor with the gripper or carried object (10.0\% and 1.0\%, \cref{fig:failure_analysis}, bottom), and under \emph{Arm} they often use the uninstructed arm (32.3\% and 29.5\%).

\paragraph{Under \textcolor{physfg}{cross-modal conflicts}, Zero-WAM follows only the video.}
Zero-WAM keeps reference-level success under \emph{Random Instruction} (41.7\%), yet drops to 23.1\% under \emph{Random Video} as it follows the substituted clip.
We omit WorldScape+Caption on this axis: since its captioner converts the video into text before the policy sees it, there is no separate video input for an instruction to override.

\subsection{Agentic VLMs Are More Robust but Still Fail to Follow Instructions}
\label{sec:exp:vlm}

\paragraph{\textcolor{viewfg}{Viewpoint} shifts, \textcolor{physfg}{conflicts}, and \textcolor{langfg}{arm specifications} barely hurt agentic policies.}
The agentic VLM columns of \Cref{tab:main} show that GPT-6 Astra and Claude Opus~5.5 reach 67.1\% and 68.6\% on the reference, higher than Zero-WAM and WorldScape+Caption, and stay near this level under multiple viewpoint changes and distractors in the robot's scene.
Astra, however, drops by 14.2\%p to 52.9\% under \emph{Instance Ambiguity}, while Opus stays at 70.0\%.
They also stay near their reference under cross-modal conflicts, where Opus drops by at most 5.7\%p, far less than Zero-WAM's 16.8\%p drop under \emph{Random Video}.
Among the specifications, they follow \emph{Arm} reliably (70.0\% for Astra and 64.3\% for Opus).

\paragraph{Yet they still fail under \textcolor{tempfg}{Speed}, \textcolor{langfg}{Repeat}, and \textcolor{langfg}{No Collision}.}
They follow the 2x speed instruction more often than ICL policies (44.3\% and 34.3\%), but only 20.0\% and 18.6\% of episodes follow the 0.5x speed instruction.
Among specifications, \emph{Repeat} reaches only 28.6\% and 42.9\%.
\emph{No Collision} shows the largest drop, to 8.6\% and 12.9\%.

\paragraph{This robustness is costly.}
Each query consumes about 10k tokens, or roughly 150k per episode, and giving more queries raises success at a proportionally higher cost (details in the supplementary).

\subsection{Policies Follow Neither Demonstrated Details Nor Instructions}
\label{sec:exp:why}

\begin{figure}[t]
\centering
\includegraphics[width=\linewidth]{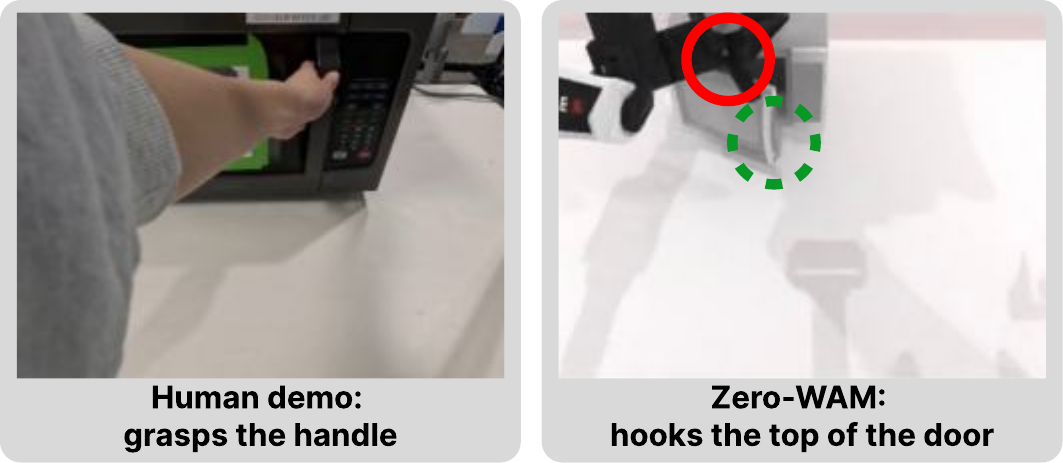}
\caption{\textbf{Zero-WAM ignores the demonstrated action.} On \textit{open\_microwave}, the demonstrator grasps the handle, while Zero-WAM hooks the door's top. Red and green circles mark the gripper contact and handle, respectively.}
\label{fig:handle}
\end{figure}

\paragraph{Target confusion and ignored requests cause failures.}
\Cref{fig:failure_analysis} shows typical Zero-WAM failures, one row per shift.
In the top row, the close 3rd-person view lets the cup hide the coaster for most of the demonstration.
The robot picks up the cup and moves it toward the coaster.
It then releases the cup beside the coaster instead of on it.
In the middle row, a phone, a can, and a box are added to the evaluation scene, and the robot grasps the phone instead of the stamp.
It knows to pick something up but not which object the demonstration specifies.
This is consistent with the 6.2\%p--9.0\%p drop under \emph{Object Ambiguity}.
The same seeds succeed without these shifts, so both failures come from the policy losing track of which object or location the demonstration specifies.
In the bottom row, the instruction tells the robot not to touch other objects.
The robot places the cup on the coaster, but the cup hits the can on the way and knocks it off the table.
The robot executes what the demonstration shows and ignores the added specification, as both families do under speed, repetition, and collision-avoidance instructions (\cref{sec:exp:axes,sec:exp:vlm}).

\paragraph{Policies do not use the affordance the demonstration shows.}
Even when a rollout succeeds, it often ignores how the human interacts with the object (\cref{fig:handle}).
On \textit{open\_microwave}, the demonstrator grasps the handle and pulls the door.
Zero-WAM instead hooks its gripper over the top edge of the door and drags it open.
The door ends up open, but not in the way the demonstration shows.
The agentic VLM policies likewise do not follow the demonstrated grasp (\eg, \textit{pour\_block\_into\_basket} in the supplementary).
Current ICL policies thus use the context to select a task but not to follow the demonstrated details and instructions that specify how to execute it, and \bench directly measures both.
\section{Conclusion}
\label{sec:conclusion}

We introduced \bench to evaluate in-context learning (ICL) robot policies by pairing real human recordings with simulated manipulation tasks under controlled shifts across five axes: viewpoint, speed, distractors, specification, and cross-modal conflict.
Our experiments reveal three main findings.
First, several video-conditioned VLA policies rely primarily on text instructions rather than the video, so aggregate scores on paired inputs can hide whether the demonstration is used at all.
Second, ICL policies that genuinely use the video read only the high-level task rather than the precise target instance or demonstrated motion. They also rarely follow speed, repetition, collision-avoidance, or video-override instructions given on top of the demonstration.
Third, agentic VLM policies handle viewpoint shifts, distractors, arm specifications, and cross-modal conflicts far more consistently, yet share the same limitations under repetition, collision avoidance, and speed control, and incur high per-episode token costs.
Together, these results show that \bench reveals whether policies actually use the demonstration video and where they fall short of executing the task as specified.

\section*{Acknowledgments}
We thank Lin Long for helpful feedback on drafts of this paper. We also thank the members of the Multimodal AI Lab (MAIL) at Sogang University and MAGIC Lab at Johns Hopkins University for insightful discussions.

{
    \small
    \bibliographystyle{ieeenat_fullname}
    \bibliography{main}
}

\clearpage
\appendix
\maketitlesupplementary

\begin{figure*}[t]
\centering
\includegraphics[width=\linewidth]{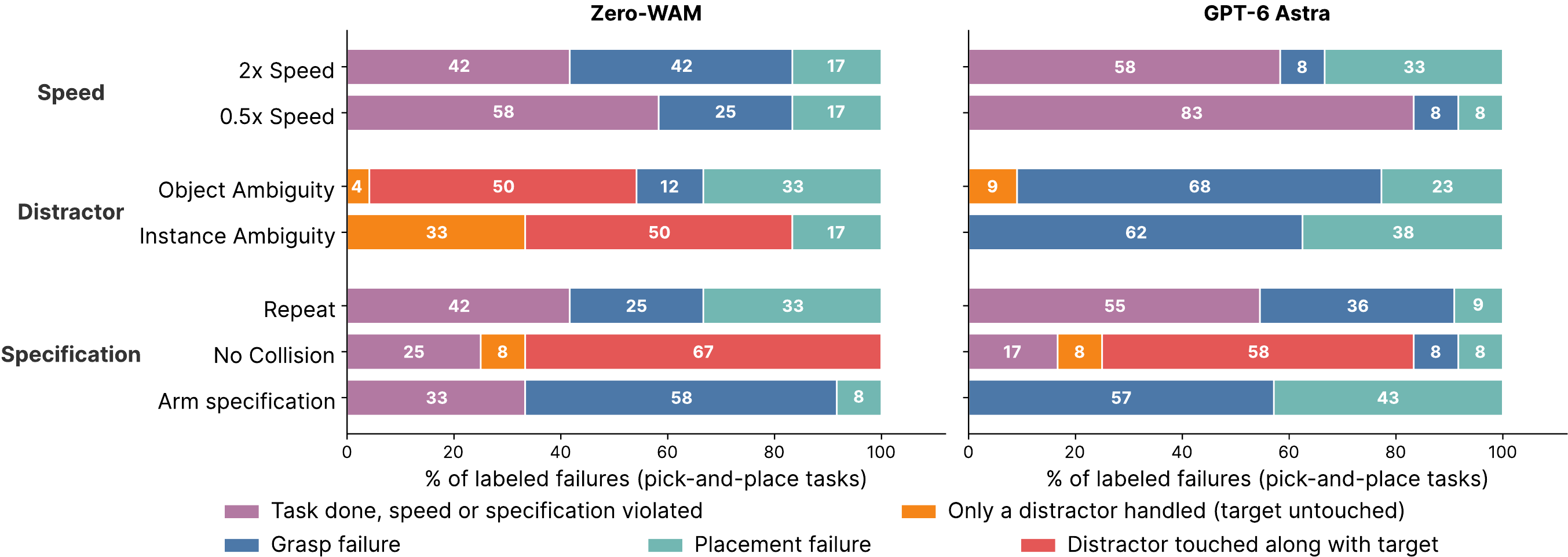}
\caption{
\textbf{Quantitative failures of Zero-WAM and Astra on \bench.}
Each bar splits the failed rollouts of one condition into causes, labeled by hand on the pick-and-place tasks (\textit{open\_microwave} excluded).
Purple marks rollouts that complete the task but violate the instruction.
Orange and red mark distractor failures, where the policy handles only a distractor or touches one while handling the target.
Details are in \cref{sec:supp:failure}.
}
\label{fig:failure_quantitative}
\end{figure*}

This appendix complements the main paper with a failure analysis, combined-shift results, a comparison of Zero-WAM and Zero-WAM+Caption, additional analyses, per-task results, benchmark details, and policy implementation details.
\Cref{sec:supp:failure} categorizes the failed rollouts of Zero-WAM and GPT-6 Astra.
\Cref{sec:supp:combined} evaluates Zero-WAM when two shifts are applied at once.
\Cref{sec:supp:zwcap} compares Zero-WAM with Zero-WAM+Caption, which replaces the demonstration video with a caption, and analyzes a failure that the caption causes.
\Cref{sec:supp:analyses} presents additional analyses on the demonstrated affordance and in-the-wild demonstrations.
\Cref{sec:supp:results} expands Tab.~4 of the main paper to individual tasks.
\Cref{sec:supp:axes} describes the tasks, human demonstration recording, distractor placement, and condition checks.
\Cref{sec:supp:impl} details each policy, the query cost of the agentic VLM policies, and the setups we excluded.
\ifarxiv
Rollout videos for each variation axis are available on our \textbf{project page} (\url{https://demoshift.github.io/}), and the full prompts, instruction strings, and evaluation \textbf{code} are available at \url{https://github.com/MYMY-young/DemoShift-Bench}.
\fi

\section{Failure Analysis: Where Do Policies Fail?}
\label{sec:supp:failure}

\Cref{fig:failure_quantitative} breaks down the failed rollouts of Zero-WAM and GPT-6 Astra on the pick-and-place tasks.
We exclude \textit{open\_microwave} because its failures concern door opening rather than grasping and placing an object.
We analyze eight shift conditions from Tab.~4 of the main paper across Speed (2x, 0.5x), evaluation-scene Distractor (\emph{Object Ambiguity} Seen and Unseen, pooled in \cref{fig:failure_quantitative}, and \emph{Instance Ambiguity}), and Specification (\emph{Repeat}, \emph{No Collision}, \emph{Arm specification}).
A rollout counts as failed under the same success criteria as in the main evaluation (Sec.~3.4 of the main paper).

For each policy, condition, and task, we randomly sample up to two failed rollouts from the evaluation logs (8 conditions $\times$ 6 tasks $\times$ 2 = 96 at most).
This gives 96 failures for Zero-WAM and 84 for GPT-6 Astra.
One author manually labels each failed rollout with a single cause after watching the video, using one of five failure categories:

\emph{(a) Task done, speed or specification violated} means the rollout completes the base task ($c_0$) but violates the added speed instruction or the Repeat, No Collision, or Arm specification ($\ell$), whereas categories (b)--(e) fail the base task itself.
For example, the policy places the cup at its default pace under a 0.5x instruction, stops after one completion under Repeat, or touches a distractor on the way under No Collision.
\emph{(b) Only a distractor handled} means the policy moves a distractor and never touches the target.
\emph{(c) Distractor touched along with target} means the policy touches a distractor while it handles the target and does not complete the task.
\emph{(d) Grasp failure} means the policy never grasps the target.
\emph{(e) Placement failure} means the policy grasps the target but does not place it correctly.
The categories are mutually exclusive, and each failed rollout receives exactly one.
When several errors occur in the same rollout, we choose the first error that makes the rollout fail.
For a few No Collision rollouts where the contact is hard to see in the video, we check the recorded contacts.
Rollouts that run out of steps are assigned to the category of the error that stopped them.

\paragraph{Under \textcolor{tempfg}{speed} instructions, policies usually keep their default pace.}
Speed violations make up 42\% and 58\% of Zero-WAM's failures and 58\% and 83\% of Astra's failures at 2x and 0.5x speed, respectively.
The remaining failures are grasp and placement errors.
Rather than rushing or slowing down and then making mistakes, Zero-WAM moves at the same pace as on the reference under both instructions, so its usual grasp and placement failures simply carry over.

\paragraph{Zero-WAM often interacts with \textcolor{distfg}{distractors}, whereas Astra usually targets the right object but misses grasps or placements.}
Zero-WAM touches or moves a distractor in 54\% of its Object Ambiguity failures and in 83\% of its Instance Ambiguity failures.
In a third of its Instance Ambiguity failures, it places a look-alike instance and never touches the target.
Astra rarely touches a distractor (9\% under Object Ambiguity and 0\% under Instance Ambiguity). Its failures are grasp and placement errors instead.

\paragraph{Both policies often fail \textcolor{langfg}{Repeat} and \textcolor{langfg}{No Collision} instructions, but Astra never uses the wrong arm under the \textcolor{langfg}{Arm specification}.}

Under Repeat, 42\% of Zero-WAM's and 55\% of Astra's failures complete the task once and stop.
Under No Collision, Zero-WAM touches a distractor while handling the target in 92\% of its failures and Astra in 75\%, with another 8\% handling only a distractor.
In 25\% and 17\% of failures, respectively, the policy still completes the task.
Astra never uses the wrong arm, while 33\% of Zero-WAM's Arm specification failures complete the task with the other arm.
Every Arm specification failure that does not complete the task still uses the instructed arm.

\begin{figure*}[t]
\centering
\includegraphics[width=\linewidth]{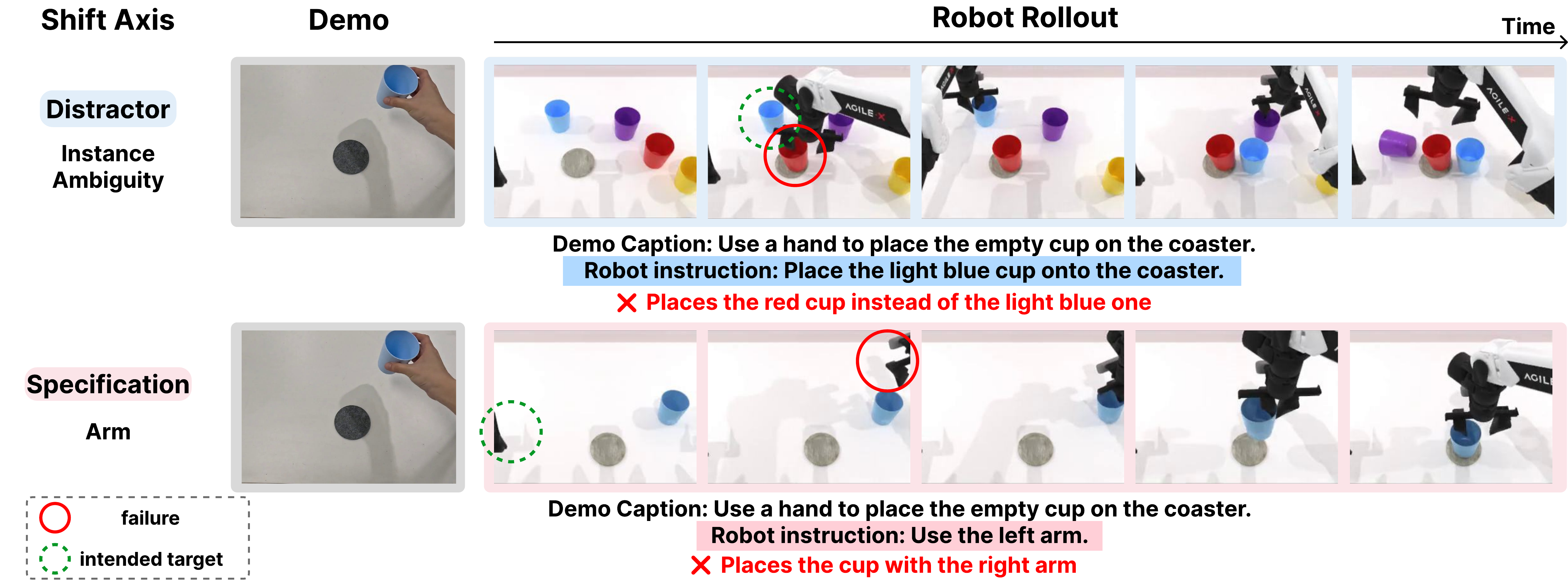}
\caption{
\textbf{Additional failure cases of Zero-WAM.}
Each row shows the human demonstration and five frames of the robot rollout.
\emph{Top}: under Instance Ambiguity, the scene contains cups of several colors and the instruction names the light blue one.
The policy places the red cup on the coaster instead.
\emph{Bottom}: under the Arm specification, the instruction asks for the left arm.
The policy places the cup correctly but uses the right arm.
Red circles mark failures, and green dashed circles mark the intended target.
Details are in \cref{sec:supp:failure}.
}
\label{fig:failure_analysis_appendix}
\end{figure*}

\paragraph{Additional qualitative examples.}
\Cref{fig:failure_analysis_appendix} extends the qualitative examples of Zero-WAM failures in Fig.~4 of the main paper with two additional conditions on \textit{place\_empty\_cup}.
Under Instance Ambiguity (\cref{fig:failure_analysis_appendix} Top), the instruction names the light blue cup, but the policy places the red cup on the coaster.
This failure belongs to category \textit{(b) Only a distractor handled}, since the policy never touches the target cup.
Under the Arm specification (\cref{fig:failure_analysis_appendix} Bottom), the instruction asks for the left arm, and the policy places the cup correctly but uses the right arm.
This failure belongs to category \textit{(a) Task done, speed or specification violated}, since the policy completes the task but violates the specification.

\providecommand{\tc}[2]{\makebox[1.9em][r]{#1}\makebox[1.7em][l]{#2}}  
\providecommand{\ac}[2]{\makebox[2.4em][r]{#1}\makebox[2.3em][l]{#2}}  
\providecommand{\zr}{\,{\scriptsize\textcolor{gray}{$\pm$0}}}

\begin{table*}[t]
\caption{\textbf{Zero-WAM under combined shifts.}
Task success rates (\%) over 20 episodes per task and condition.
A combined shift applies one distractor condition and one viewpoint condition at the same time.
Small colored numbers give the change from the reference (\%p).
Condition definitions follow Sec.~3.3 and Tab.~2 of the main paper, and details are in \cref{sec:supp:combined}.
}
\centering
\footnotesize
\renewcommand{\tc}[2]{#1#2} 
\renewcommand{\ac}[2]{#1#2}
\setlength{\tabcolsep}{2pt}
\renewcommand{\arraystretch}{1.15}
\begin{tabularx}{\textwidth}{@{}ll *{8}{>{\centering\arraybackslash}X}@{}}
\toprule
\textbf{Axis} & \textbf{Condition} &
 \textbf{\shortstack{Open\\Microwave}} &
 \textbf{\shortstack{Object\\to Scale}} &
 \textbf{\shortstack{Move\\Stapler}} &
 \textbf{\shortstack{Stamp\\Seal}} &
 \textbf{\shortstack{Place\\Bread}} &
 \textbf{\shortstack{Place\\Cup}} &
 \textbf{\shortstack{Stack\\Blocks}} &
 \textbf{Avg.} \\
\midrule
\rowcolor{gray!12}
Reference & Human Demo ($V_0, c_0, E_0$) & \tc{20\%}{} & \tc{25\%}{} & \tc{75\%}{} & \tc{30\%}{} & \tc{35\%}{} & \tc{65\%}{} & \tc{0\%}{} & \ac{35.7\%}{} \\
\midrule
\rowcolor{gray!12}
\multicolumn{10}{@{}l}{\textit{Single shift}} \\
Viewpoint  & Close 3rd-Person        & \tc{40\%}{\up{20}} & \tc{20\%}{\dn{5}} & \tc{85\%}{\up{10}} & \tc{55\%}{\up{25}} & \tc{20\%}{\dn{15}} & \tc{35\%}{\dn{30}} & \tc{5\%}{\up{5}} & \ac{37.1\%}{\up{1.4}} \\
           & Handheld Moving         & \tc{40\%}{\up{20}} & \tc{25\%}{\zr} & \tc{65\%}{\dn{10}} & \tc{25\%}{\dn{5}} & \tc{25\%}{\dn{10}} & \tc{25\%}{\dn{40}} & \tc{0\%}{\zr} & \ac{29.3\%}{\dn{6.4}} \\
\cmidrule(l){1-10}
Distractor & Object Ambiguity (Seen) & \tc{40\%}{\up{20}} & \tc{10\%}{\dn{15}} & \tc{55\%}{\dn{20}} & \tc{20\%}{\dn{10}} & \tc{25\%}{\dn{10}} & \tc{70\%}{\up{5}} & \tc{5\%}{\up{5}} & \ac{32.1\%}{\dn{3.6}} \\
           & Instance Ambiguity      & \tc{25\%}{\up{5}} & \tc{5\%}{\dn{20}} & \tc{55\%}{\dn{20}} & \tc{10\%}{\dn{20}} & \tc{0\%}{\dn{35}} & \tc{45\%}{\dn{20}} & \tc{0\%}{\zr} & \ac{20.0\%}{\dn{15.7}} \\
\midrule
\rowcolor{gray!12}
\multicolumn{10}{@{}l}{\textit{Combined shifts} (Distractor $\times$ Viewpoint)} \\
\multicolumn{2}{@{}l}{Object Ambiguity (Seen) $\times$ Close 3rd-Person} & \tc{65\%}{\up{45}} & \tc{25\%}{\zr} & \tc{50\%}{\dn{25}} & \tc{20\%}{\dn{10}} & \tc{15\%}{\dn{20}} & \tc{30\%}{\dn{35}} & \tc{5\%}{\up{5}} & \ac{30.0\%}{\dn{5.7}} \\
\multicolumn{2}{@{}l}{Object Ambiguity (Seen) $\times$ Handheld Moving}  & \tc{40\%}{\up{20}} & \tc{15\%}{\dn{10}} & \tc{60\%}{\dn{15}} & \tc{25\%}{\dn{5}} & \tc{25\%}{\dn{10}} & \tc{15\%}{\dn{50}} & \tc{0\%}{\zr} & \ac{25.7\%}{\dn{10.0}} \\
\multicolumn{2}{@{}l}{Instance Ambiguity $\times$ Handheld Moving}       & \tc{10\%}{\dn{10}} & \tc{0\%}{\dn{25}} & \tc{25\%}{\dn{50}} & \tc{5\%}{\dn{25}} & \tc{5\%}{\dn{30}} & \tc{5\%}{\dn{60}} & \tc{0\%}{\zr} & \ac{7.1\%}{\dn{28.6}} \\
\bottomrule
\end{tabularx}
\label{tab:combined}
\end{table*}

\section{Combined Shifts}
\label{sec:supp:combined}

In practice, a demonstration often differs from the evaluation scene in more than one way at once.
For example, a person may film a demonstration with a handheld phone while the evaluation scene contains clutter.
We therefore test whether shifts compound when they occur together.
A \textcolor{viewfg}{viewpoint} shift changes the camera that films the demonstration.
We use Close 3rd-Person and Handheld Moving.
A \textcolor{distfg}{distractor} shift adds objects to the evaluation scene.
We use Object Ambiguity (Seen) and Instance Ambiguity.
We pair a viewpoint shift with a distractor shift, since the two change different inputs of the policy.
This gives three combinations, Object Ambiguity (Seen) with Close 3rd-Person, Object Ambiguity (Seen) with Handheld Moving, and Instance Ambiguity with Handheld Moving.
\Cref{tab:combined} reports Zero-WAM when two shifts are applied at once.
Each combined condition uses the same 20 episodes per task as its single-shift conditions.
Every combination lowers success below both of its single shifts.

\paragraph{Adding a \textcolor{viewfg}{viewpoint} shift to \textcolor{distfg}{Object Ambiguity (Seen)} usually lowers success only slightly further.}
With Close 3rd-Person, success reaches 30.0\%, below 32.1\% for Object Ambiguity (Seen) and 37.1\% for Close 3rd-Person.
With Handheld Moving, it reaches 25.7\%, below 32.1\% for Object Ambiguity (Seen) and 29.3\% for Handheld Moving.
Both combinations stay at or between their single-shift rates on most tasks.
The largest drop is on \textit{place\_empty\_cup}, which falls to 30\% and 15\% from 70\% under Object Ambiguity (Seen) alone.

\paragraph{Adding the Handheld Moving \textcolor{viewfg}{viewpoint} to \textcolor{distfg}{Instance Ambiguity} lowers success much further.}
Success reaches only 7.1\%, compared with 20.0\% for Instance Ambiguity and 29.3\% for Handheld Moving.
It stays at or below both single shifts on six of the seven tasks.
The drop is large even on tasks that each shift alone barely affects.
On \textit{move\_stapler\_pad}, success falls to 25\%, compared with 55\% for Instance Ambiguity and 65\% for Handheld Moving.
On \textit{place\_empty\_cup}, it falls to 5\%, compared with 45\% and 25\%.
\begin{table*}[t]
\caption{\textbf{Zero-WAM+Caption per-task results on \bench.}
Task success rates (\%) over 30 episodes per task and condition, discussed in \cref{sec:supp:zwcap}.
Zero-WAM receives no demonstration video, only the WorldScape+Caption instruction for each condition.
Small colored numbers give the change from the reference (\%p).
The last column gives the change in the average from the original Zero-WAM under the same condition (\%p, \cref{tab:zerowam_full}).
Condition definitions follow Sec.~3.3 and Tab.~2 of the main paper.}
\centering
\footnotesize
\setlength{\tabcolsep}{2pt}
\renewcommand{\arraystretch}{1.12}
\begin{tabularx}{\textwidth}{@{}ll *{9}{>{\centering\arraybackslash}X}@{}}
\toprule
\textbf{Axis} & \textbf{Condition} &
 \textbf{\shortstack{Open\\Microwave}} &
 \textbf{\shortstack{Object\\to Scale}} &
 \textbf{\shortstack{Move\\Stapler}} &
 \textbf{\shortstack{Stamp\\Seal}} &
 \textbf{\shortstack{Place\\Bread}} &
 \textbf{\shortstack{Place\\Cup}} &
 \textbf{\shortstack{Stack\\Blocks}} &
 \textbf{Avg.} &
 {\scriptsize\textbf{\shortstack{$\Delta$ vs.\\Zero-WAM}}} \\
\midrule
\rowcolor{gray!12}
Reference & Human Demo ($V_0, c_0, E_0$) & 43\% & 7\% & 30\% & 63\% & 53\% & 80\% & 7\% & 40.5\% & $+$0.6 \\
\midrule
Viewpoint & Top-View & 40\%\dn{3} & 23\%\up{16} & 33\%\up{3} & 60\%\dn{3} & 40\%\dn{13} & 67\%\dn{13} & 7\%\,{\scriptsize\textcolor{gray}{$\pm$0}} & 38.6\%\dn{1.9} & $-$5.4 \\
 & Close 3rd-Person & 40\%\dn{3} & 30\%\up{23} & 40\%\up{10} & 23\%\dn{40} & 30\%\dn{23} & 60\%\dn{20} & 17\%\up{10} & 34.3\%\dn{6.2} & $-$1.4 \\
 & Distant 3rd-Person & 37\%\dn{6} & 30\%\up{23} & 90\%\up{60} & 63\%\,{\scriptsize\textcolor{gray}{$\pm$0}} & 43\%\dn{10} & 53\%\dn{27} & 3\%\dn{4} & 45.7\%\up{5.2} & $+$9.1 \\
 & Handheld Moving & 33\%\dn{10} & 27\%\up{20} & 30\%\,{\scriptsize\textcolor{gray}{$\pm$0}} & 40\%\dn{23} & 37\%\dn{16} & 87\%\up{7} & 0\%\dn{7} & 36.2\%\dn{4.3} & $+$1.9 \\
\midrule
Speed & 2x Speed Instruction & 30\%\dn{13} & 0\%\dn{7} & 17\%\dn{13} & 0\%\dn{63} & 17\%\dn{36} & 0\%\dn{80} & 0\%\dn{7} & 9.0\%\dn{31.4} & $+$4.1 \\
 & 0.5x Speed Instruction & 27\%\dn{16} & 10\%\up{3} & 23\%\dn{7} & 13\%\dn{50} & 10\%\dn{43} & 10\%\dn{70} & 0\%\dn{7} & 13.3\%\dn{27.1} & $+$2.4 \\
\midrule
Distractor & In Demo & 30\%\dn{13} & 23\%\up{16} & 40\%\up{10} & 53\%\dn{10} & 30\%\dn{23} & 90\%\up{10} & 7\%\,{\scriptsize\textcolor{gray}{$\pm$0}} & 39.0\%\dn{1.4} & $+$3.0 \\
 & Object Ambiguity (Seen) & 30\%\dn{13} & 7\%\,{\scriptsize\textcolor{gray}{$\pm$0}} & 20\%\dn{10} & 17\%\dn{46} & 43\%\dn{10} & 77\%\dn{3} & 3\%\dn{4} & 28.1\%\dn{12.4} & $-$2.8 \\
 & Object Ambiguity (Unseen) & 43\%\,{\scriptsize\textcolor{gray}{$\pm$0}} & 7\%\,{\scriptsize\textcolor{gray}{$\pm$0}} & 40\%\up{10} & 20\%\dn{43} & 23\%\dn{30} & 67\%\dn{13} & 7\%\,{\scriptsize\textcolor{gray}{$\pm$0}} & 29.5\%\dn{11.0} & $-$3.1 \\
 & Instance Ambiguity & 20\%\dn{23} & 13\%\up{6} & 27\%\dn{3} & 7\%\dn{56} & 3\%\dn{50} & 17\%\dn{63} & 0\%\dn{7} & 12.4\%\dn{28.1} & $-$7.0 \\
\midrule
Specification & Repeat & 3\%\dn{40} & 0\%\dn{7} & 0\%\dn{30} & 0\%\dn{63} & 0\%\dn{53} & 0\%\dn{80} & 0\%\dn{7} & 0.5\%\dn{40.0} & $-$2.4 \\
 & No Collision & 17\%\dn{26} & 0\%\dn{7} & 0\%\dn{30} & 0\%\dn{63} & 3\%\dn{50} & 33\%\dn{47} & 0\%\dn{7} & 7.6\%\dn{32.9} & $-$2.4 \\
 & Arm & 13\%\dn{30} & 10\%\up{3} & 23\%\dn{7} & 43\%\dn{20} & 20\%\dn{33} & 50\%\dn{30} & 3\%\dn{4} & 23.3\%\dn{17.1} & $-$9.0 \\
\bottomrule
\end{tabularx}
\label{tab:zwcap_full}
\end{table*}

\begin{figure*}[t]
\centering
\includegraphics[width=\linewidth]{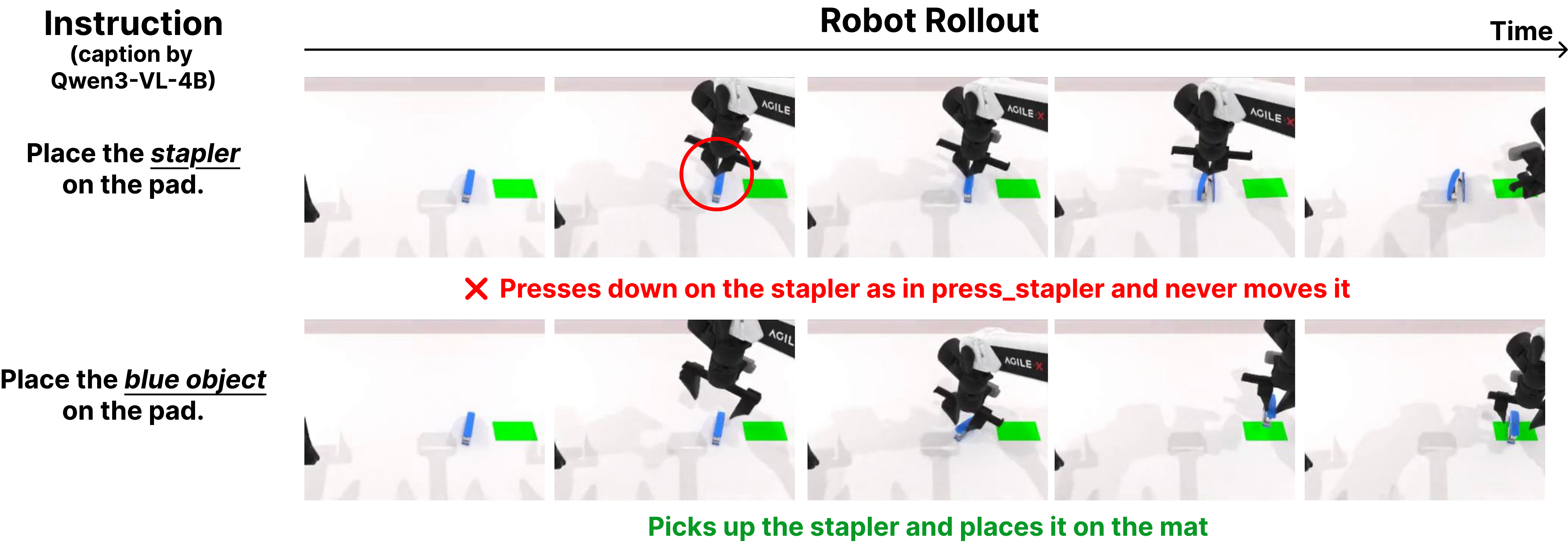}
\caption{\textbf{Instruction wording changes the executed skill of Zero-WAM+Caption on Move Stapler.}
Both rows show the same scene.
Qwen3-VL-4B writes a different instruction from each human demonstration (left).
The instruction from the reference demonstration names the stapler explicitly, ``Place \emph{the stapler} on the pad.''
With this instruction, the policy presses down on the stapler as in the training task \textit{press\_stapler} and fails (top).
The instruction from the distant third-person demonstration does not mention the stapler, ``Place \emph{the blue object} on the pad.''
With this instruction, the policy moves the stapler onto the mat (bottom).
Discussed in \cref{sec:supp:text_bottleneck}.
}
\label{fig:qualitative_caption}
\end{figure*}
\begin{figure*}[t]
\centering
\includegraphics[width=\textwidth]{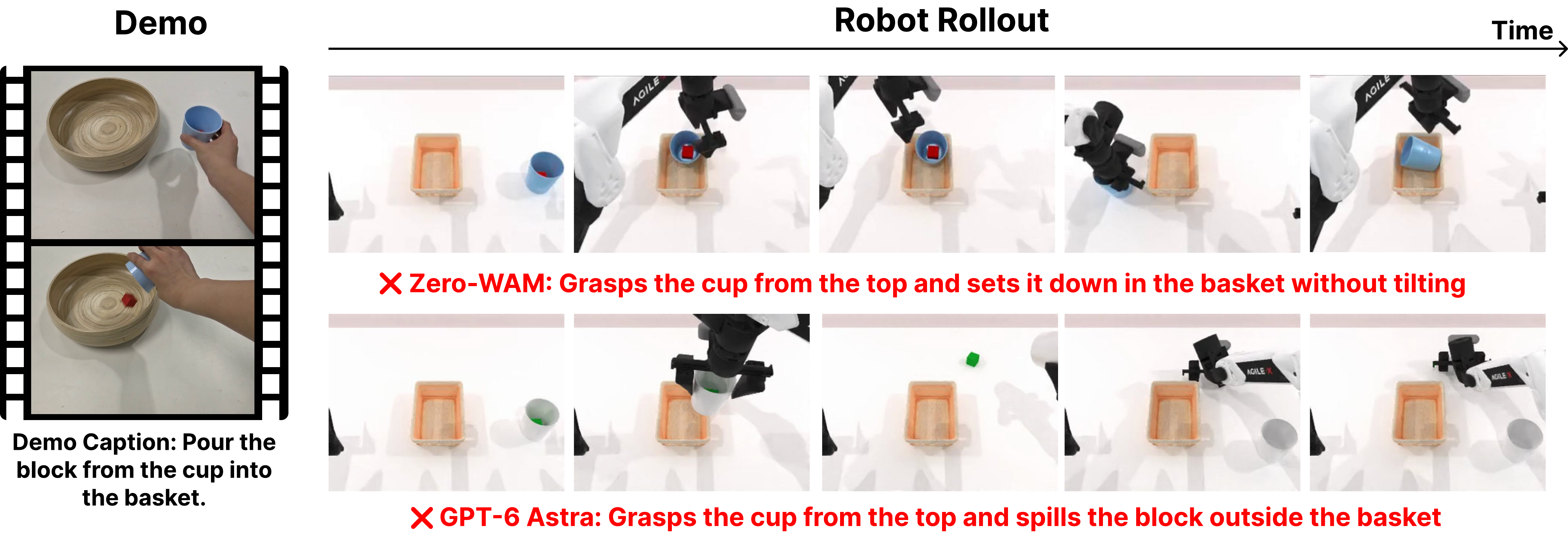}
\caption{\textbf{Rollouts on the additional reorientation task \textit{pour\_block\_into\_basket}.}
The human demonstration (left) grasps the cup from the side and tilts it over the basket to pour the block in.
Pouring requires this side grasp, but both policies grasp the cup from the top and fail.
Zero-WAM sets the cup down in the basket without tilting it (top).
GPT-6 Astra spills the block outside the basket (bottom).
Discussed in \cref{sec:supp:motion}.}
\label{fig:qualitative_pour}
\end{figure*}

\section{Comparing Zero-WAM and Zero-WAM+Caption}
\label{sec:supp:zwcap}

\Cref{tab:zwcap_full} reports Zero-WAM+Caption, which receives no demonstration video and only the instruction that Qwen3-VL-4B writes from it.
The last column gives the change from the original Zero-WAM under the same condition.
On the reference, Zero-WAM+Caption reaches 40.5\%, close to the 39.9\% of Zero-WAM.
Across the other conditions, the two stay within 10\%p of each other.
Zero-WAM+Caption also shows a drop pattern across axes similar to that of Zero-WAM.
\textcolor{viewfg}{Viewpoint} shifts and distractors in the demonstration change success by at most 6.2\%p from the reference, as they do for Zero-WAM.
\textcolor{tempfg}{Speed} instructions lower success by 27.1\%p to 31.4\%p, compared with 29.0\%p to 35.0\%p for Zero-WAM.
Among the \textcolor{distfg}{distractor} conditions, Instance Ambiguity causes the largest drop for both policies ($-$28.1\%p and $-$20.5\%p).
\textcolor{langfg}{Repeat} and \textcolor{langfg}{No Collision} lower success by 32.9\%p to 40.0\%p, compared with 29.9\%p to 37.0\%p for Zero-WAM.
The \textcolor{langfg}{Arm specification} is the only condition with a clearly larger drop for Zero-WAM+Caption ($-$17.1\%p versus $-$7.6\%p).

\subsection{Failure Analysis: Overfitting to a Training Task}
\label{sec:supp:text_bottleneck}
Replacing the demonstration video with a generated caption can make a policy rely on links between specific words and skills it learned in training.
This can lead to behavior that the demonstration does not show.
We observe this failure on \textit{Move Stapler} task, where the robot must move a stapler onto a mat.

The Move Stapler columns of \cref{tab:zerowam_full,tab:zwcap_full} show this failure.
With the reference demonstration video, Zero-WAM succeeds in 78\% of episodes (\cref{tab:zerowam_full}).
When we replace the video with the caption Qwen3-VL-4B writes from it, ``Place the stapler on the pad,'' success drops to 30\% (\cref{tab:zwcap_full}).
The caption written from the distant third-person demonstration is worded differently, ``Place the blue object on the pad.''
With this caption, success rises to 90\%.
The two captions describe the same task, but their success rates differ by 60\%p.
To understand this gap, we examine the rollouts under the two captions qualitatively.

\Cref{fig:qualitative_caption} shows this behavior in the same evaluation scene.
With the first caption, Zero-WAM+Caption presses the stapler down instead of moving it, as in the training task \textit{press\_stapler}.
With the second caption, it moves the stapler onto the mat.
The word ``stapler'' may recall the learned \textit{press\_stapler} skill, even though the instruction asks for a different action.

These results point to a failure mode of replacing the demonstration video with a caption.
The policy may follow links between instruction words and learned skills rather than the demonstrated action.
The demonstration video shows the intended action directly, which may reduce such reliance.

\section{Additional Analyses}
\label{sec:supp:analyses}

\subsection{Policies Ignore the Demonstrated Affordance}
\label{sec:supp:motion}
A demonstration shows not only which task to perform but also how to grasp the object.
We test whether policies follow this grasp on a task that needs a specific one.
\Cref{fig:qualitative_pour} shows rollout frames of Zero-WAM and GPT-6 Astra on an additional reorientation task, \textit{pour\_block\_into\_basket}, outside the seven benchmark tasks.
In the demonstration, the human grasps the cup from the side and tilts it to pour the block into the basket.
Following this affordance requires the same side grasp, since a cup held from the side can be tilted over the basket.
Neither policy uses it.
Both grasp the cup from the top instead and fail to pour the block.
Zero-WAM sets the cup down in the basket without tilting it, and GPT-6 Astra spills the block outside the basket.
Both policies thus infer the task from the demonstration but not the grasp that it shows, as Zero-WAM does on \textit{open\_microwave} in Fig.~5 of the main paper.

\begin{table}[t]
\caption{\textbf{In-the-wild demonstration comparison.}
Zero-WAM success rates (\%) over 50 episodes per task with three demonstration sources.
HumanGen~\citep{zero-wam} is the generated human demonstration dataset used by Zero-WAM, created by inpainting a human hand over simulated robot trajectories so that the camera view and object layout match the simulator.
DemoShift is our real tabletop recording ($V_0$).
The in-the-wild clips come from YouTube~\citep{wild_microwave} for \textit{open\_microwave} and EgoDex~\citep{egodex} for \textit{place\_bread\_basket}.
\Cref{fig:wild} shows a frame from each source, and details are in \cref{sec:supp:inthewild}.
}
\centering
\footnotesize
\setlength{\tabcolsep}{6pt}
\renewcommand{\arraystretch}{1.15}
\begin{tabular}{@{}lcc@{}}
\toprule
\textbf{Demonstration Source} & \textbf{\textit{open\_microwave}} & \textbf{\textit{place\_bread\_basket}} \\
\midrule
HumanGen~\citep{zero-wam} & 64\% & 42\% \\
DemoShift ($V_0$, ours) & 36\% & 34\% \\
In-the-wild clip & 52\% & 22\% \\
\bottomrule
\end{tabular}
\label{tab:inthewild}
\end{table}
\begin{figure}[t]
\centering
\includegraphics[width=\linewidth]{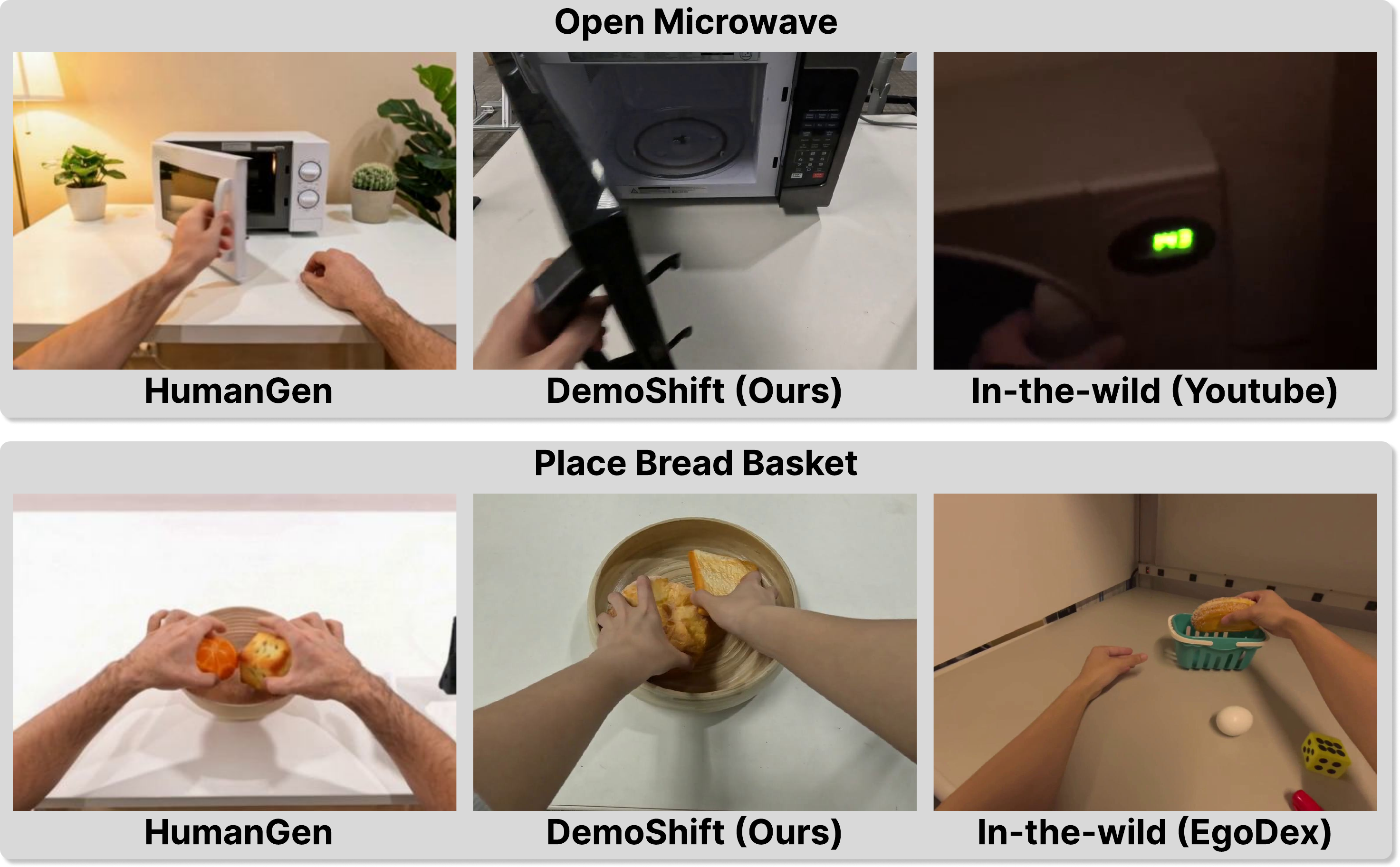}
\caption{\textbf{Demonstration sources in the in-the-wild comparison.}
Each row shows one frame from the generated HumanGen demonstration~\citep{zero-wam}, our real human demonstration, and an in-the-wild clip for the same task.
The in-the-wild clips come from YouTube~\citep{wild_microwave} for \textit{open\_microwave} and EgoDex~\citep{egodex} for \textit{place\_bread\_basket}.
Zero-WAM success with each source is in \cref{tab:inthewild}, and details are in \cref{sec:supp:inthewild}.}
\label{fig:wild}
\end{figure}

\subsection{In-the-Wild Demonstrations}
\label{sec:supp:inthewild}
Our benchmark recordings use a single demonstrator and tabletop setup so that each shift axis varies in isolation.
Public online videos relax this control and change the person, object instance, camera motion, and background at once.
To test this setting, we replace the demonstration of \textit{open\_microwave} with a 3\,s clip from a public YouTube video (CC BY)\footnote{``GoldStar Intellowave microwave runs when door is ajar'' by HTFCirno2000 (2011), \url{https://www.youtube.com/watch?v=z601TdeWsL4}.}

and that of \textit{place\_bread\_basket} with an egocentric clip from EgoDex~\citep{egodex}.

\Cref{fig:wild} shows one frame from each demonstration source for both tasks.
HumanGen~\citep{zero-wam} is the generated human demonstration dataset used by Zero-WAM, which inpaints a human hand over simulated robot trajectories.
The YouTube clip shows an older microwave in a dim room filmed with a moving handheld camera, where the hand appears only briefly as it opens the door.
The EgoDex clip shows different bread items and a different basket on a cluttered table.

\Cref{tab:inthewild} compares Zero-WAM's success with these three sources.
Moving from HumanGen to our human demonstrations lowers success on both tasks (64\% to 36\% on \textit{open\_microwave} and 42\% to 34\% on \textit{place\_bread\_basket}).
The in-the-wild clips shift performance in opposite directions, to 52\% on \textit{open\_microwave} and 22\% on \textit{place\_bread\_basket}.
Because online clips change viewpoint, object appearance, and background clutter at the same time, it is hard to tell which factor helps or hurts the policy.
Varying one axis at a time in \bench avoids this ambiguity.

\section{Per-Task Expansion of the Main Results}
\label{sec:supp:results}

\Cref{tab:zerowam_full,tab:worldscape_full,tab:astra_full,tab:opus_full} expand Tab.~4 of the main paper, which reports success rates across all conditions on \bench, to individual tasks.
They cover Zero-WAM, WorldScape+Caption, GPT-6 Astra, and Claude Opus~5.5, respectively.
Each row matches a condition of Tab.~4 of the main paper, and its average equals the value reported there.
The per-task results follow the same pattern as the averages.
Speed and Specification are the hardest axes for every policy, and Instance Ambiguity lowers the WAM policies the most among the distractor conditions.
The agentic VLM policies stay near their reference under most other shifts.

\begin{table*}[t]
\caption{\textbf{Zero-WAM per-task results on \bench.}
Task success rates (\%) over 50 episodes per task and condition, discussed in \cref{sec:supp:results}.
Small colored numbers give the change from the reference (\%p).
Condition definitions follow Sec.~3.3 and Tab.~2 of the main paper.}
\centering
\footnotesize
\setlength{\tabcolsep}{4pt}
\renewcommand{\arraystretch}{1.12}
\begin{tabularx}{\textwidth}{@{}ll *{8}{>{\centering\arraybackslash}X}@{}}
\toprule
\textbf{Axis} & \textbf{Condition} &
 \textbf{\shortstack{Open\\Microwave}} &
 \textbf{\shortstack{Object\\to Scale}} &
 \textbf{\shortstack{Move\\Stapler}} &
 \textbf{\shortstack{Stamp\\Seal}} &
 \textbf{\shortstack{Place\\Bread}} &
 \textbf{\shortstack{Place\\Cup}} &
 \textbf{\shortstack{Stack\\Blocks}} &
 \textbf{Avg.} \\
\midrule
\rowcolor{gray!12}
Reference & Human Demo ($V_0, c_0, E_0$) & 36\% & 19\% & 78\% & 36\% & 34\% & 74\% & 2\% & 39.9\% \\
\midrule
Viewpoint & Top-View & 50\%\up{14} & 36\%\up{17} & 84\%\up{6} & 48\%\up{12} & 18\%\dn{16} & 70\%\dn{4} & 2\%\,{\scriptsize\textcolor{gray}{$\pm$0}} & 44.0\%\up{4.1} \\
 & Close 3rd-Person & 38\%\up{2} & 18\%\dn{1} & 80\%\up{2} & 52\%\up{16} & 22\%\dn{12} & 36\%\dn{38} & 4\%\up{2} & 35.7\%\dn{4.2} \\
 & Distant 3rd-Person & 40\%\up{4} & 16\%\dn{3} & 76\%\dn{2} & 60\%\up{24} & 32\%\dn{2} & 30\%\dn{44} & 2\%\,{\scriptsize\textcolor{gray}{$\pm$0}} & 36.6\%\dn{3.3} \\
 & Handheld Moving & 54\%\up{18} & 20\%\up{1} & 70\%\dn{8} & 26\%\dn{10} & 36\%\up{2} & 34\%\dn{40} & 0\%\dn{2} & 34.3\%\dn{5.6} \\
\midrule
Speed & 2x Speed Instruction & 10\%\dn{26} & 2\%\dn{17} & 0\%\dn{78} & 0\%\dn{36} & 16\%\dn{18} & 4\%\dn{70} & 2\%\,{\scriptsize\textcolor{gray}{$\pm$0}} & 4.9\%\dn{35.0} \\
 & 0.5x Speed Instruction & 24\%\dn{12} & 10\%\dn{9} & 8\%\dn{70} & 22\%\dn{14} & 4\%\dn{30} & 8\%\dn{66} & 0\%\dn{2} & 10.9\%\dn{29.0} \\
\midrule
Distractor & In Demo & 36\%\,{\scriptsize\textcolor{gray}{$\pm$0}} & 28\%\up{9} & 60\%\dn{18} & 24\%\dn{12} & 26\%\dn{8} & 76\%\up{2} & 2\%\,{\scriptsize\textcolor{gray}{$\pm$0}} & 36.0\%\dn{3.9} \\
 & Object Ambiguity (Seen) & 40\%\up{4} & 16\%\dn{3} & 46\%\dn{32} & 20\%\dn{16} & 22\%\dn{12} & 68\%\dn{6} & 4\%\up{2} & 30.9\%\dn{9.0} \\
 & Object Ambiguity (Unseen) & 50\%\up{14} & 10\%\dn{9} & 52\%\dn{26} & 16\%\dn{20} & 38\%\up{4} & 60\%\dn{14} & 2\%\,{\scriptsize\textcolor{gray}{$\pm$0}} & 32.6\%\dn{7.3} \\
 & Instance Ambiguity & 20\%\dn{16} & 8\%\dn{11} & 54\%\dn{24} & 10\%\dn{26} & 0\%\dn{34} & 44\%\dn{30} & 0\%\dn{2} & 19.4\%\dn{20.5} \\
\midrule
Specification & Repeat & 20\%\dn{16} & 0\%\dn{19} & 0\%\dn{78} & 0\%\dn{36} & 0\%\dn{34} & 0\%\dn{74} & 0\%\dn{2} & 2.9\%\dn{37.0} \\
 & No Collision & 10\%\dn{26} & 0\%\dn{19} & 4\%\dn{74} & 0\%\dn{36} & 4\%\dn{30} & 52\%\dn{22} & 0\%\dn{2} & 10.0\%\dn{29.9} \\
 & Arm & 14\%\dn{22} & 26\%\up{7} & 70\%\dn{8} & 44\%\up{8} & 22\%\dn{12} & 42\%\dn{32} & 8\%\up{6} & 32.3\%\dn{7.6} \\
\midrule
Cross-Modal & Random Video & 44\%\up{8} & 4\%\dn{15} & 52\%\dn{26} & 20\%\dn{16} & 28\%\dn{6} & 10\%\dn{64} & 4\%\up{2} & 23.1\%\dn{16.8} \\
Conflict & Random Instruction & 38\%\up{2} & 26\%\up{7} & 78\%\,{\scriptsize\textcolor{gray}{$\pm$0}} & 42\%\up{6} & 32\%\dn{2} & 72\%\dn{2} & 4\%\up{2} & 41.7\%\up{1.8} \\
\bottomrule
\end{tabularx}
\label{tab:zerowam_full}
\end{table*}
\begin{table*}[t]
\caption{\textbf{WorldScape+Caption per-task results on \bench.}
Task success rates (\%) over 30 episodes per task and condition, discussed in \cref{sec:supp:results,sec:supp:text_bottleneck}.
The policy receives an instruction that Qwen3-VL-4B writes from the human demonstration of each condition.
Small colored numbers give the change from the reference (\%p).
Condition definitions follow Sec.~3.3 and Tab.~2 of the main paper.}
\centering
\footnotesize
\setlength{\tabcolsep}{4pt}
\renewcommand{\arraystretch}{1.12}
\begin{tabularx}{\textwidth}{@{}ll *{8}{>{\centering\arraybackslash}X}@{}}
\toprule
\textbf{Axis} & \textbf{Condition} &
 \textbf{\shortstack{Open\\Microwave}} &
 \textbf{\shortstack{Object\\to Scale}} &
 \textbf{\shortstack{Move\\Stapler}} &
 \textbf{\shortstack{Stamp\\Seal}} &
 \textbf{\shortstack{Place\\Bread}} &
 \textbf{\shortstack{Place\\Cup}} &
 \textbf{\shortstack{Stack\\Blocks}} &
 \textbf{Avg.} \\
\midrule
\rowcolor{gray!12}
Reference & Human Demo ($V_0, c_0, E_0$) & 27\% & 20\% & 7\% & 57\% & 60\% & 83\% & 0\% & 36.2\% \\
\midrule
Viewpoint & Top-View & 37\%\up{10} & 23\%\up{3} & 13\%\up{6} & 50\%\dn{7} & 63\%\up{3} & 80\%\dn{3} & 0\%\,{\scriptsize\textcolor{gray}{$\pm$0}} & 38.1\%\up{1.9} \\
 & Close 3rd-Person & 23\%\dn{4} & 23\%\up{3} & 7\%\,{\scriptsize\textcolor{gray}{$\pm$0}} & 37\%\dn{20} & 63\%\up{3} & 60\%\dn{23} & 0\%\,{\scriptsize\textcolor{gray}{$\pm$0}} & 30.5\%\dn{5.7} \\
 & Distant 3rd-Person & 33\%\up{6} & 23\%\up{3} & 77\%\up{70} & 53\%\dn{4} & 47\%\dn{13} & 73\%\dn{10} & 0\%\,{\scriptsize\textcolor{gray}{$\pm$0}} & 43.8\%\up{7.6} \\
 & Handheld Moving & 17\%\dn{10} & 23\%\up{3} & 13\%\up{6} & 57\%\,{\scriptsize\textcolor{gray}{$\pm$0}} & 67\%\up{7} & 87\%\up{4} & 3\%\up{3} & 38.1\%\up{1.9} \\
\midrule
Speed & 2x Speed Instruction & 20\%\dn{7} & 7\%\dn{13} & 0\%\dn{7} & 27\%\dn{30} & 23\%\dn{37} & 43\%\dn{40} & 0\%\,{\scriptsize\textcolor{gray}{$\pm$0}} & 17.1\%\dn{19.1} \\
 & 0.5x Speed Instruction & 17\%\dn{10} & 3\%\dn{17} & 7\%\,{\scriptsize\textcolor{gray}{$\pm$0}} & 13\%\dn{44} & 10\%\dn{50} & 7\%\dn{76} & 0\%\,{\scriptsize\textcolor{gray}{$\pm$0}} & 8.1\%\dn{28.1} \\
\midrule
Distractor & In Demo & 43\%\up{16} & 27\%\up{7} & 0\%\dn{7} & 47\%\dn{10} & 50\%\dn{10} & 80\%\dn{3} & 0\%\,{\scriptsize\textcolor{gray}{$\pm$0}} & 35.2\%\dn{1.0} \\
 & Object Ambiguity (Seen) & 20\%\dn{7} & 17\%\dn{3} & 23\%\up{16} & 20\%\dn{37} & 53\%\dn{7} & 63\%\dn{20} & 0\%\,{\scriptsize\textcolor{gray}{$\pm$0}} & 28.1\%\dn{8.1} \\
 & Object Ambiguity (Unseen) & 27\%\,{\scriptsize\textcolor{gray}{$\pm$0}} & 3\%\dn{17} & 17\%\up{10} & 43\%\dn{14} & 53\%\dn{7} & 67\%\dn{16} & 0\%\,{\scriptsize\textcolor{gray}{$\pm$0}} & 30.0\%\dn{6.2} \\
 & Instance Ambiguity & 17\%\dn{10} & 17\%\dn{3} & 3\%\dn{4} & 3\%\dn{54} & 10\%\dn{50} & 20\%\dn{63} & 0\%\,{\scriptsize\textcolor{gray}{$\pm$0}} & 10.0\%\dn{26.2} \\
\midrule
Specification & Repeat & 0\%\dn{27} & 0\%\dn{20} & 0\%\dn{7} & 0\%\dn{57} & 0\%\dn{60} & 0\%\dn{83} & 0\%\,{\scriptsize\textcolor{gray}{$\pm$0}} & 0.0\%\dn{36.2} \\
 & No Collision & 3\%\dn{24} & 0\%\dn{20} & 0\%\dn{7} & 0\%\dn{57} & 0\%\dn{60} & 3\%\dn{80} & 0\%\,{\scriptsize\textcolor{gray}{$\pm$0}} & 1.0\%\dn{35.2} \\
 & Arm & 20\%\dn{7} & 27\%\up{7} & 7\%\,{\scriptsize\textcolor{gray}{$\pm$0}} & 63\%\up{6} & 30\%\dn{30} & 57\%\dn{26} & 3\%\up{3} & 29.5\%\dn{6.7} \\
\bottomrule
\end{tabularx}
\label{tab:worldscape_full}
\end{table*}

\begin{table*}[t]
\caption{\textbf{GPT-6 Astra per-task results on \bench.}
Task success rates (\%) over 10 episodes per task and condition, discussed in \cref{sec:supp:results}.
Small colored numbers give the change from the reference (\%p).
Condition definitions follow Sec.~3.3 and Tab.~2 of the main paper.}
\centering
\footnotesize
\setlength{\tabcolsep}{4pt}
\renewcommand{\arraystretch}{1.12}
\begin{tabularx}{\textwidth}{@{}ll *{8}{>{\centering\arraybackslash}X}@{}}
\toprule
\textbf{Axis} & \textbf{Condition} &
 \textbf{\shortstack{Open\\Microwave}} &
 \textbf{\shortstack{Object\\to Scale}} &
 \textbf{\shortstack{Move\\Stapler}} &
 \textbf{\shortstack{Stamp\\Seal}} &
 \textbf{\shortstack{Place\\Bread}} &
 \textbf{\shortstack{Place\\Cup}} &
 \textbf{\shortstack{Stack\\Blocks}} &
 \textbf{Avg.} \\
\midrule
\rowcolor{gray!12}
Reference & Human Demo ($V_0, c_0, E_0$) & 20\% & 80\% & 90\% & 100\% & 70\% & 50\% & 60\% & 67.1\% \\
\midrule
Viewpoint & Top-View & 30\%\up{10} & 80\%\,{\scriptsize\textcolor{gray}{$\pm$0}} & 100\%\up{10} & 100\%\,{\scriptsize\textcolor{gray}{$\pm$0}} & 80\%\up{10} & 80\%\up{30} & 70\%\up{10} & 77.1\%\up{10.0} \\
 & Close 3rd-Person & 30\%\up{10} & 80\%\,{\scriptsize\textcolor{gray}{$\pm$0}} & 90\%\,{\scriptsize\textcolor{gray}{$\pm$0}} & 100\%\,{\scriptsize\textcolor{gray}{$\pm$0}} & 50\%\dn{20} & 100\%\up{50} & 60\%\,{\scriptsize\textcolor{gray}{$\pm$0}} & 72.9\%\up{5.8} \\
 & Distant 3rd-Person & 10\%\dn{10} & 90\%\up{10} & 90\%\,{\scriptsize\textcolor{gray}{$\pm$0}} & 100\%\,{\scriptsize\textcolor{gray}{$\pm$0}} & 60\%\dn{10} & 70\%\up{20} & 60\%\,{\scriptsize\textcolor{gray}{$\pm$0}} & 68.6\%\up{1.5} \\
 & Handheld Moving & 10\%\dn{10} & 80\%\,{\scriptsize\textcolor{gray}{$\pm$0}} & 100\%\up{10} & 100\%\,{\scriptsize\textcolor{gray}{$\pm$0}} & 40\%\dn{30} & 50\%\,{\scriptsize\textcolor{gray}{$\pm$0}} & 60\%\,{\scriptsize\textcolor{gray}{$\pm$0}} & 62.9\%\dn{4.2} \\
\midrule
Speed & 2x Speed Instruction & 30\%\up{10} & 40\%\dn{40} & 70\%\dn{20} & 70\%\dn{30} & 20\%\dn{50} & 30\%\dn{20} & 50\%\dn{10} & 44.3\%\dn{22.8} \\
 & 0.5x Speed Instruction & 40\%\up{20} & 30\%\dn{50} & 0\%\dn{90} & 10\%\dn{90} & 30\%\dn{40} & 30\%\dn{20} & 0\%\dn{60} & 20.0\%\dn{47.1} \\
\midrule
Distractor & In Demo & 0\%\dn{20} & 80\%\,{\scriptsize\textcolor{gray}{$\pm$0}} & 90\%\,{\scriptsize\textcolor{gray}{$\pm$0}} & 100\%\,{\scriptsize\textcolor{gray}{$\pm$0}} & 40\%\dn{30} & 60\%\up{10} & 60\%\,{\scriptsize\textcolor{gray}{$\pm$0}} & 61.4\%\dn{5.7} \\
 & Object Ambiguity (Seen) & 20\%\,{\scriptsize\textcolor{gray}{$\pm$0}} & 70\%\dn{10} & 80\%\dn{10} & 100\%\,{\scriptsize\textcolor{gray}{$\pm$0}} & 60\%\dn{10} & 60\%\up{10} & 60\%\,{\scriptsize\textcolor{gray}{$\pm$0}} & 64.3\%\dn{2.8} \\
 & Object Ambiguity (Unseen) & 50\%\up{30} & 70\%\dn{10} & 80\%\dn{10} & 60\%\dn{40} & 40\%\dn{30} & 60\%\up{10} & 60\%\,{\scriptsize\textcolor{gray}{$\pm$0}} & 60.0\%\dn{7.1} \\
 & Instance Ambiguity & 0\%\dn{20} & 40\%\dn{40} & 100\%\up{10} & 100\%\,{\scriptsize\textcolor{gray}{$\pm$0}} & 20\%\dn{50} & 50\%\,{\scriptsize\textcolor{gray}{$\pm$0}} & 60\%\,{\scriptsize\textcolor{gray}{$\pm$0}} & 52.9\%\dn{14.2} \\
\midrule
Specification & Repeat & 0\%\dn{20} & 40\%\dn{40} & 20\%\dn{70} & 90\%\dn{10} & 20\%\dn{50} & 30\%\dn{20} & 0\%\dn{60} & 28.6\%\dn{38.5} \\
 & No Collision & 20\%\,{\scriptsize\textcolor{gray}{$\pm$0}} & 10\%\dn{70} & 0\%\dn{90} & 0\%\dn{100} & 10\%\dn{60} & 20\%\dn{30} & 0\%\dn{60} & 8.6\%\dn{58.5} \\
 & Arm & 30\%\up{10} & 80\%\,{\scriptsize\textcolor{gray}{$\pm$0}} & 100\%\up{10} & 100\%\,{\scriptsize\textcolor{gray}{$\pm$0}} & 40\%\dn{30} & 50\%\,{\scriptsize\textcolor{gray}{$\pm$0}} & 90\%\up{30} & 70.0\%\up{2.9} \\
\midrule
Cross-Modal & Random Video & 40\%\up{20} & 70\%\dn{10} & 90\%\,{\scriptsize\textcolor{gray}{$\pm$0}} & 60\%\dn{40} & 60\%\dn{10} & 70\%\up{20} & 70\%\up{10} & 65.7\%\dn{1.4} \\
Conflict & Random Instruction & 50\%\up{30} & 80\%\,{\scriptsize\textcolor{gray}{$\pm$0}} & 100\%\up{10} & 100\%\,{\scriptsize\textcolor{gray}{$\pm$0}} & 40\%\dn{30} & 40\%\dn{10} & 80\%\up{20} & 70.0\%\up{2.9} \\
\bottomrule
\end{tabularx}
\label{tab:astra_full}
\end{table*}
\begin{table*}[t]
\caption{\textbf{Claude Opus~5.5 per-task results on \bench.}
Task success rates (\%) over 10 episodes per task and condition, discussed in \cref{sec:supp:results}.
Small colored numbers give the change from the reference (\%p).
Condition definitions follow Sec.~3.3 and Tab.~2 of the main paper.}
\centering
\footnotesize
\setlength{\tabcolsep}{4pt}
\renewcommand{\arraystretch}{1.12}
\begin{tabularx}{\textwidth}{@{}ll *{8}{>{\centering\arraybackslash}X}@{}}
\toprule
\textbf{Axis} & \textbf{Condition} &
 \textbf{\shortstack{Open\\Microwave}} &
 \textbf{\shortstack{Object\\to Scale}} &
 \textbf{\shortstack{Move\\Stapler}} &
 \textbf{\shortstack{Stamp\\Seal}} &
 \textbf{\shortstack{Place\\Bread}} &
 \textbf{\shortstack{Place\\Cup}} &
 \textbf{\shortstack{Stack\\Blocks}} &
 \textbf{Avg.} \\
\midrule
\rowcolor{gray!12}
Reference & Human Demo ($V_0, c_0, E_0$) & 30\% & 80\% & 100\% & 100\% & 50\% & 70\% & 50\% & 68.6\% \\
\midrule
Viewpoint & Top-View & 20\%\dn{10} & 80\%\,{\scriptsize\textcolor{gray}{$\pm$0}} & 80\%\dn{20} & 100\%\,{\scriptsize\textcolor{gray}{$\pm$0}} & 80\%\up{30} & 80\%\up{10} & 80\%\up{30} & 74.3\%\up{5.7} \\
 & Close 3rd-Person & 20\%\dn{10} & 50\%\dn{30} & 80\%\dn{20} & 100\%\,{\scriptsize\textcolor{gray}{$\pm$0}} & 80\%\up{30} & 50\%\dn{20} & 60\%\up{10} & 62.9\%\dn{5.7} \\
 & Distant 3rd-Person & 30\%\,{\scriptsize\textcolor{gray}{$\pm$0}} & 80\%\,{\scriptsize\textcolor{gray}{$\pm$0}} & 90\%\dn{10} & 100\%\,{\scriptsize\textcolor{gray}{$\pm$0}} & 50\%\,{\scriptsize\textcolor{gray}{$\pm$0}} & 80\%\up{10} & 100\%\up{50} & 75.7\%\up{7.1} \\
 & Handheld Moving & 40\%\up{10} & 90\%\up{10} & 90\%\dn{10} & 100\%\,{\scriptsize\textcolor{gray}{$\pm$0}} & 40\%\dn{10} & 70\%\,{\scriptsize\textcolor{gray}{$\pm$0}} & 40\%\dn{10} & 67.1\%\dn{1.5} \\
\midrule
Speed & 2x Speed Instruction & 20\%\dn{10} & 40\%\dn{40} & 30\%\dn{70} & 50\%\dn{50} & 0\%\dn{50} & 80\%\up{10} & 20\%\dn{30} & 34.3\%\dn{34.3} \\
 & 0.5x Speed Instruction & 10\%\dn{20} & 30\%\dn{50} & 20\%\dn{80} & 10\%\dn{90} & 40\%\dn{10} & 20\%\dn{50} & 0\%\dn{50} & 18.6\%\dn{50.0} \\
\midrule
Distractor & In Demo & 20\%\dn{10} & 90\%\up{10} & 90\%\dn{10} & 100\%\,{\scriptsize\textcolor{gray}{$\pm$0}} & 50\%\,{\scriptsize\textcolor{gray}{$\pm$0}} & 80\%\up{10} & 60\%\up{10} & 70.0\%\up{1.4} \\
 & Object Ambiguity (Seen) & 40\%\up{10} & 80\%\,{\scriptsize\textcolor{gray}{$\pm$0}} & 100\%\,{\scriptsize\textcolor{gray}{$\pm$0}} & 90\%\dn{10} & 40\%\dn{10} & 90\%\up{20} & 50\%\,{\scriptsize\textcolor{gray}{$\pm$0}} & 70.0\%\up{1.4} \\
 & Object Ambiguity (Unseen) & 40\%\up{10} & 90\%\up{10} & 100\%\,{\scriptsize\textcolor{gray}{$\pm$0}} & 70\%\dn{30} & 40\%\dn{10} & 60\%\dn{10} & 40\%\dn{10} & 62.9\%\dn{5.7} \\
 & Instance Ambiguity & 10\%\dn{20} & 60\%\dn{20} & 100\%\,{\scriptsize\textcolor{gray}{$\pm$0}} & 100\%\,{\scriptsize\textcolor{gray}{$\pm$0}} & 80\%\up{30} & 70\%\,{\scriptsize\textcolor{gray}{$\pm$0}} & 70\%\up{20} & 70.0\%\up{1.4} \\
\midrule
Specification & Repeat & 10\%\dn{20} & 50\%\dn{30} & 90\%\dn{10} & 80\%\dn{20} & 40\%\dn{10} & 30\%\dn{40} & 0\%\dn{50} & 42.9\%\dn{25.7} \\
 & No Collision & 30\%\,{\scriptsize\textcolor{gray}{$\pm$0}} & 10\%\dn{70} & 0\%\dn{100} & 0\%\dn{100} & 0\%\dn{50} & 50\%\dn{20} & 0\%\dn{50} & 12.9\%\dn{55.7} \\
 & Arm & 40\%\up{10} & 90\%\up{10} & 80\%\dn{20} & 90\%\dn{10} & 20\%\dn{30} & 40\%\dn{30} & 90\%\up{40} & 64.3\%\dn{4.3} \\
\midrule
Cross-Modal & Random Video & 30\%\,{\scriptsize\textcolor{gray}{$\pm$0}} & 80\%\,{\scriptsize\textcolor{gray}{$\pm$0}} & 80\%\dn{20} & 60\%\dn{40} & 60\%\up{10} & 80\%\up{10} & 50\%\,{\scriptsize\textcolor{gray}{$\pm$0}} & 62.9\%\dn{5.7} \\
Conflict & Random Instruction & 20\%\dn{10} & 90\%\up{10} & 100\%\,{\scriptsize\textcolor{gray}{$\pm$0}} & 100\%\,{\scriptsize\textcolor{gray}{$\pm$0}} & 40\%\dn{10} & 60\%\dn{10} & 40\%\dn{10} & 64.3\%\dn{4.3} \\
\bottomrule
\end{tabularx}
\label{tab:opus_full}
\end{table*}

\section{Benchmark Details}
\label{sec:supp:axes}

\subsection{Tasks}
\Cref{tab:tasks} lists the seven RoboTwin~2.0 tasks (Sec.~3.2 of the main paper) and their real human demonstration recordings.
Each task uses six recordings in evaluation, the reference $V_0$ and five demonstration-side variations.
\textit{place\_object\_scale} has one set of recordings for each of its three objects.
The reference demonstrations last 4.4 to 7.4\,s.
Each task keeps one caption $c_0$ for all of its recordings.

\begin{table*}[t]
\caption{\textbf{Tasks and real human recordings in \bench.} The seven tasks follow Zero-WAM's unseen-task evaluation split~\citep{zero-wam}, and each $c_0$ follows the caption of Zero-WAM's official demonstration for that task, with the object color and active hand changed only where they differ from our recordings. Length is the duration of the reference demonstration $V_0$ given to the policy. $^\ast$\textit{place\_object\_scale} uses one set of recordings per object (bell, stapler, mouse), with the object name in $c_0$ changed accordingly. Details are in \cref{sec:supp:axes}.}
\centering
\footnotesize
\setlength{\tabcolsep}{4pt}
\renewcommand{\arraystretch}{1.15}
\begin{tabularx}{\textwidth}{@{}l>{\raggedright\arraybackslash}Xcc>{\raggedright\arraybackslash}X@{}}
\toprule
\textbf{Task ID} & \textbf{Task Goal} & \textbf{Videos} & \textbf{Length (s)} & \textbf{Reference Instruction ($c_0$)} \\
\midrule
\textit{open\_microwave} & Open the microwave door & 6 & 5.8 & Open the microwave door with one hand. \\
\textit{place\_object\_scale} & Pick up the object and place it onto the scale & 18$^\ast$ & 4.4 & Use one hand to pick up the blue bell object and place it on the digital scale.$^\ast$ \\
\textit{move\_stapler\_pad} & Pick up the stapler and place it onto the target pad & 6 & 4.4 & Use left hand to pick up the blue stapler and place it on the pink mat. \\
\textit{stamp\_seal} & Pick up the stamp and place it onto the target mat & 6 & 5.8 & Pick up the gray block and place it on the teal mat. \\
\textit{place\_bread\_basket} & Pick up the bread and place it into the basket & 6 & 5.4 & Simultaneously use both hands to pick up a bread from the left and a bread from the right, and place them into a wooden bowl in the center. \\
\textit{place\_empty\_cup} & Pick up the empty cup and place it onto the coaster & 6 & 5.8 & Use a hand to place the empty cup on the coaster \\
\textit{stack\_blocks\_three} & Stack three colored blocks in the demonstrated order & 6 & 7.4 & Use hands to move the red block to the center of the table, stack the green block on the red block, and stack the blue block on the green block \\
\midrule
\textbf{Total} & 7 tasks (Zero-WAM's unseen-task split) & \textbf{54} & -- & -- \\
\bottomrule
\end{tabularx}
\label{tab:tasks}
\end{table*}

\subsection{Human Demonstration Recording}
\label{sec:supp:recording}
\begin{figure}[t]
\centering
\includegraphics[width=0.9\linewidth]{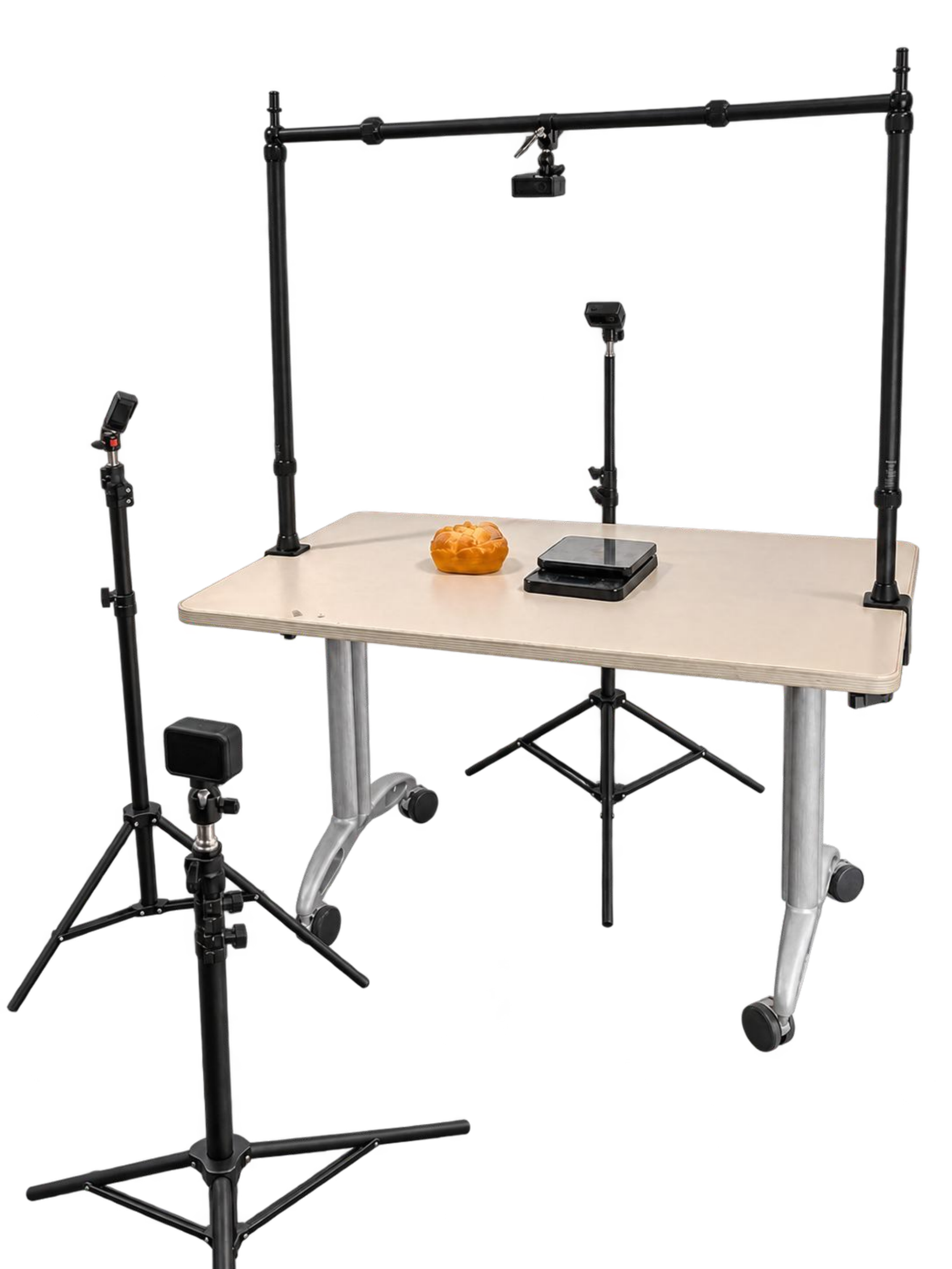}
\caption{
\textbf{Recording setup for the human demonstrations.}
Four cameras record each demonstration at the same time: the reference view behind the table, the top view on the overhead frame, and the close and distant third-person views on tripods.
Details are in \cref{sec:supp:recording}.}
\label{fig:camera_setting}
\end{figure}
\Cref{fig:camera_setting} shows the recording setup of the human demonstrations.
A single demonstrator performs every task on one table.
Four GoPro HERO12 Black cameras record the demonstrations.
The reference view (\emph{Human Demo}, $V_0$) is egocentric, like the robot's head camera.
The \emph{Top-View} camera hangs from the frame above the table and looks straight down on the workspace.
The \emph{Close 3rd-Person} camera stands on a low tripod near the table.
The \emph{Distant 3rd-Person} camera stands on a tall tripod farther away and shows the demonstrator's full body.
The four cameras record the same demonstration at once, so the views differ while the hand motion stays identical.
We record \emph{Handheld Moving} separately at the same table, with a person holding the camera and moving it.
The \emph{In Demo} distractor condition is also recorded separately, with the same table and the reference camera.

\subsection{Distractor Assets, Placement, and Condition Checks}
\label{sec:supp:distractors}
Seen distractors are RoboTwin~2.0 assets that serve as manipulated objects in other RoboTwin tasks (toy car, can, Rubik's cube, phone, tea box, coffee box).
Unseen distractors are RoboTwin assets that never appear as task objects (fluted block, tissue box, small speaker, pen cup, notebook).
Distractors are placed with RoboTwin's cluttered-object sampler at random table positions and yaw angles.
They stay outside a padded exclusion zone around each task object and do not overlap each other.
Unlike the default sampler, we resample until all distractors are placed (up to 2{,}000 attempts).
Each layout is saved per seed and replayed identically for every policy, on the same seeds as the reference condition.
We use two unseen distractors on \textit{open\_microwave}, where the microwave leaves too little free tabletop space.
We also exclude the block-shaped assets (Rubik's cube, fluted block) from \textit{stamp\_seal}, whose seal resembles a wooden block.

\paragraph{Instance Ambiguity.}
The scene adds look-alike instances of the task object.
They differ from the target only in color, or in shape for the bread and in model for the stapler.
On \textit{open\_microwave}, a white microwave stands next to the black target, which sits on the left or right depending on the seed.
The target is the instance shown in the human demonstration, and the robot instruction names it by color.
Moving another instance to the goal counts as a failure.

\paragraph{No Collision.}
Distractors are placed between the manipulated object and its target, so a direct path touches them.
To make room for them, we raise the minimum object-to-target distance of each task (\eg, 0.30\,m on \textit{place\_empty\_cup} and 0.22\,m on \textit{move\_stapler\_pad}) and discard seeds that cannot meet it.
On \textit{open\_microwave}, distractors are placed at random because there is no carried object.
An episode succeeds only if the task succeeds, no part of the robot touches a distractor, and no distractor moves by more than 1 cm.

\paragraph{Repeat.}
After the first completion, the policy must return the manipulated object to within 3\,cm (in the horizontal plane) of its initial position and complete the task a second time.
On \textit{open\_microwave}, it must instead close the door below 10\% of its joint range before the second opening.
Unlike single-completion conditions, which end at task success, \emph{Repeat} runs until the full step or query budget expires.
The evaluator can thus verify that the task is completed exactly twice rather than repeated further.
\emph{Repeat} uses the same step and query budget as the reference condition.
This budget suffices when both cycles are executed cleanly, \eg, 90\% for GPT-6 Astra on \textit{stamp\_seal} and 90\% and 80\% for Claude Opus~5.5 on \textit{move\_stapler\_pad} and \textit{stamp\_seal} (\cref{tab:astra_full,tab:opus_full}).

\section{ICL Policy Implementation Details}
\label{sec:supp:impl}

\subsection{VLA and WAM Policies}

Following SeeTraceAct~\citep{seetraceact}, we re-implement UniSkill~\citep{uniskill} and Vid2Robot~\citep{vid2robot} on the GR00T N1.5~\citep{gr00t} backbone and train them with their respective objectives.
Zero-WAM~\citep{zero-wam} observes RGB images from the head and both wrist cameras, without depth or object poses.
The demonstration is the full clip at 12\,fps, encoded into VAE latents and paired with the caption $c_0$.
For WorldScape+Caption~\citep{worldscape_policy}, Qwen3-VL-4B receives 16 uniformly sampled demonstration frames, without the task name or caption, and writes a single task instruction.
Condition-specific sentences (\eg, specifications) are then appended to this instruction.
The policy uses a text-conditioned checkpoint fine-tuned on the RoboTwin training tasks with end-effector actions.
Zero-WAM+Caption uses the released Zero-WAM checkpoint without the demonstration video and receives the same instruction through its text-conditioning stream.

\subsection{Agentic VLM Policies}
\label{sec:supp:vlm}

Our agentic VLM policies build on the end-effector agent harness of RoboProbe~\citep{roboprobe}.
We query GPT-6 Astra through the Codex CLI and Claude Opus~5.5 through the Claude Code CLI, both at high reasoning effort.
A query takes about 15\,s for Astra and 12\,s for Opus (median).
Each policy observes RGB images from the head and both wrist cameras, without depth or object poses.
The policy also receives the demonstration, sampled at 2\,fps plus the final frame.

The prompt lists the demonstration frames and caption, the instruction, the world frame and table height, the reach of each arm, the head-camera calibration, the current state of each arm, and the two most recent steps.

A shortened version follows, where values in angle brackets are filled at each step and ``...'' marks omitted text.
The full prompt is in our released code.

\newsavebox{\promptbox}
\begin{lrbox}{\promptbox}
\begin{minipage}{\dimexpr\linewidth-2\fboxsep-2\fboxrule\relax}
\scriptsize
\begin{verbatim}
You control a two-armed robot (...) in a simulator.
Images 1-<n> are frames of a demonstration of the
task, in time order, ...
Demonstration caption: "<caption>".
Instruction: <instruction>
World frame: ... The table surface is at z = 0.741.
Measured reach ...
Cameras: Image <k> is the current head camera view;
Image <k+1> shows the two wrist cameras. ...
Image <j> is the head view at call <c>; your answer
then was <answer> and the result: <feedback>.
Measured state now (...): left: x=<v>, ...,
gripper=<v>; right: ...
Earlier steps: <summaries>
Answer with ONLY a JSON object, no other text:
{"plan": "<one short sentence>",
 "commands": [{"targets": {"<arm>_<dim>": value,
 ...}}, ...], ...}
...
\end{verbatim}
\end{minipage}
\end{lrbox}
\vspace{2pt}
\noindent\fbox{\usebox{\promptbox}}
\vspace{2pt}

Since the policy must output world-frame targets without depth, the head-camera calibration includes both intrinsics and extrinsics.
The system prompt does not name the task.

At each query, the model answers with a short plan and up to three commands.
Each command sets an absolute end-effector target for one or both arms.
A target consists of a position, an orientation relative to a straight-down grasp, and a gripper opening.
A motion planner executes each target, and the outcome returns to the model as text at the next query.
Each query includes the head images, answers, and execution results of the two most recent queries.
An episode ends only at task success or when the query budget runs out (detailed below; \emph{Repeat} runs to the full budget), so the agent cannot end it by declaring the task done.

\paragraph{Query budget and token cost.}
\label{sec:supp:cost}
Both agentic VLM policies run under a fixed budget of 15 queries per episode (20 on \textit{open\_microwave} and \textit{stack\_blocks\_three}).
Extending GPT-6 Astra's failed reference episodes on these two tasks to 40 queries raises success from 20\% to 40\% (with no further gains past 30 queries) and from 60\% to 90\%, respectively, so a larger budget recovers some failures.
This headroom is costly: each query consumes about 10k tokens, or roughly 150k per episode and over 200M per model across \bench, whereas VLA and WAM policies run locally at control rate.
As a reference budget, a successful Zero-WAM episode calls its model about 10 times on average (one 32-step action chunk per call; 5 on \textit{move\_stapler\_pad} to 22 on \textit{open\_microwave}), and the agentic VLM policies use a similar number of queries in their successful episodes (12.3 for GPT-6 Astra and 8.6 for Claude Opus~5.5 on the same tasks).

\subsection{Policies Excluded from the Evaluation}
\label{sec:supp:excluded}
We also tried two other setups but excluded them because they could not perform the benchmark tasks even under the reference condition.
We fine-tuned $\pi_{0.5}$~\citep{pi05} on the 43 RoboTwin~2.0 tasks that remain after holding out our seven benchmark tasks from its 50 tasks.
It did not succeed on any of the seven held-out benchmark tasks.
We also conditioned WorldScape Policy~2.0 directly on the demonstration video.
It failed with both released checkpoints and after fine-tuning on human videos.
We therefore evaluate WorldScape only through captions (WorldScape+Caption).

\end{document}